\documentclass{article}
\usepackage[T1]{fontenc}
\usepackage{iclr2027_conference,times}

\usepackage{amsmath}
\usepackage{amssymb}
\usepackage{amsthm}\usepackage{booktabs}
\usepackage{enumitem}
\setlist[itemize]{leftmargin=*,itemsep=1pt,parsep=0pt,topsep=0pt,
    partopsep=0pt,before=\vspace{-0.2em}}
\usepackage{colortbl}
\usepackage{float}
\usepackage{graphicx}
\usepackage{multirow}
\usepackage{needspace}
\usepackage{placeins}
\usepackage{wrapfig}
\usepackage{capt-of}
\usepackage{subcaption}
\DeclareCaptionFont{diagnostic}{\fontsize{8}{9}\selectfont}
\usepackage{xspace}
\usepackage{hyperref}
\usepackage{url}

\newcommand{\method}{{ZymPro}\xspace}
\newcommand{\methodvariant}[1]{\mbox{{ZymPro}\textnormal{\textbackslash}\textsc{#1}}\xspace}
\newcommand{\enzyme}{\ensuremath{\mathcal{E}}}
\newcommand{\reactants}{\ensuremath{\mathcal{R}}}
\newcommand{\product}{\ensuremath{\mathcal{P}}}
\definecolor{bestpink}{rgb}{0.93,0,0.50}
\newcommand{\bestresult}[1]{\textcolor{bestpink}{#1}}
\newcommand{\secondresult}[1]{\underline{#1}}
\colorlet{rebuttalblue}{black}
\newcommand{\rev}[1]{#1}

\theoremstyle{definition}
\newtheorem{problem}{Problem}

\title{\raggedright\method: Transition-Aware Generative
\mbox{Modeling} of Enzymatic Reaction Processes}

\author{%
Chenao Li$^{1}$, Xubo Zhang$^{2,3}$, Yaochi Guo$^{1}$, Yuliang Yan$^{1}$, Shuo Yan$^{1}$, Enyan Dai$^{1}$%
\thanks{Corresponding author: \href{mailto:enyandai@hkust-gz.edu.cn}{\texttt{enyandai@hkust-gz.edu.cn}}.}\\[3pt]
\small $^{1}$The Hong Kong University of Science and Technology (Guangzhou), Guangzhou, China\\
\small $^{2}$Institute of Biophysics, Chinese Academy of Sciences, Beijing, China\\
\small $^{3}$University of Chinese Academy of Sciences, Beijing, China}

\iclrfinalcopy

\begin{document}

\maketitle

\begin{abstract}
Enzymatic reactions are fundamental to biological processes and underpin a wide range of biotechnological applications. During these reactions, transition states represent key molecular configurations that reflect enzyme-specific catalytic environments, which lower the activation barriers to product formation. However, despite extensive research on enzymatic reaction prediction, transition states remain underexplored in generative modeling, leaving unclear how they can support reaction prediction.
Thus, we introduce \method for generative modeling of
enzymatic reaction processes through explicit transition-state \rev{geometry} generation. \method employs energy-based process supervision from \rev{computational reaction paths} and introduces
a novel process-corrected diffusion that refines denoising predictions toward the
\rev{computational transition-state references}.
The learned process knowledge is then transferred to
product generation and enzyme compatibility ranking. Extensive experiments demonstrate that \method achieves strong performance in
enzyme compatibility ranking for unseen reaction rules and high accuracy in
product generation for unseen products. The code is available at
\url{https://github.com/Ao-LiChen/ZymPro}.
\end{abstract}

\section{Introduction}
\label{sec:introduction}

\begin{wrapfigure}{r}{0.52\textwidth}
    \vspace{-1em}
    \centering
    \includegraphics[width=\linewidth]{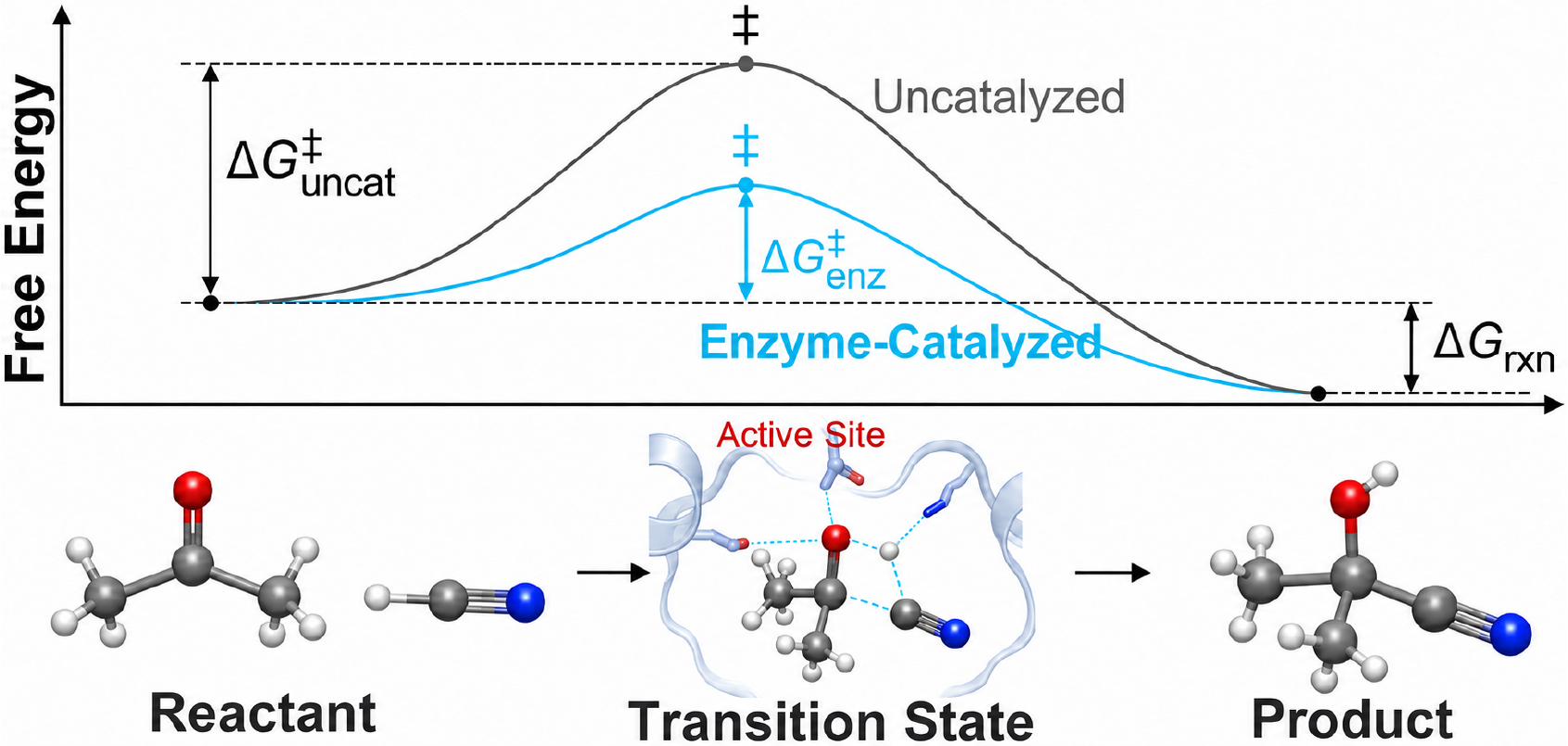}
    \vspace{-1.5em}
    \caption{Enzyme catalysis through transition-state stabilization that lowers the activation free-energy.}
    \label{fig:transition-state-motivation}
    \vspace{-1em}
\end{wrapfigure}

Enzymes accelerate biochemical transformations by reshaping reaction pathways
through their active-site environments. As illustrated in
Fig.~\ref{fig:transition-state-motivation}, reactants pass through a
transition-state configuration before forming products. Unlike uncatalyzed reactions that follow intrinsic pathways, enzymes guide this transformation by providing specific active-site environments that stabilize the transition state. Through transition-state stabilization, enzymes reduce the activation free-energy barrier $\Delta G^\ddagger$, thereby accelerating the reaction without changing the overall reaction free-energy difference and equilibrium \cite{warshel2006electrostatic,schramm2011enzymatic}.

The transition state represents the key molecular configuration in enzyme catalysis. Unlike uncatalyzed reactions that follow intrinsic reaction pathways, enzymes regulate biochemical transformations by selectively stabilizing transition-state configurations through enzyme-specific catalytic environments. Transition-state stabilization plays a critical role in catalytic efficiency, enzyme specificity, and product selectivity. For example, transition-state stabilization enhances catalytic efficiency in ketosteroid isomerase and Kemp eliminase and influences product selectivity in enzymatic Alder–ene reactions \cite{fried2014electricfields,blomberg2013precision,ohashi2020alderene}. Therefore, transition states provide essential  information for understanding enzymatic reaction processes.


Since transition states encode enzyme-dependent process information linking reactants to products, explicitly modeling them is valuable. Existing studies on enzymatic reaction modeling can be split into two areas. The first focuses on enzyme-reaction discrimination. CLIPZyme \cite{mikhael2024clipzyme} contrastively aligns enzymes with pseudo transition-state graphs, while ReactZyme \mbox{\cite{hua2024reactzyme}} models enzyme-reaction compatibility from multiple reaction views. However, these approaches focus on discrimination rather than modeling the transition-state mediated generative process. The second focuses on product generation. Sequence-to-sequence models such as Molecular Transformer~\cite{schwaller2019moleculartransformer,lee2019moleculartransformer} directly map reactants to products, but overlook enzyme-mediated catalysis and the transition states underlying product formation. Initial efforts such as TSDiff and GoFlow \cite{kim2024tsdiff,galustian2025goflow} incorporate transition states into generative reaction modeling. However, their original formulations require product information and ignore enzyme-specific catalytic effects. Therefore, we aim to investigate transition-aware generative modeling of enzymatic reaction processes.

To capture the catalytic processes underlying enzymatic transformations, we propose to investigate transition-aware generative modeling of enzymatic reaction processes. This objective raises two major challenges: \textit{First}, accurate transition-state annotations are essential for modeling the reaction process connecting reactants and products. However, transition states exist only fleetingly and cannot be isolated as stable species, making their experimental characterization difficult and reliable supervision scarce. Therefore, a key challenge is how to learn transition-aware generative processes in the absence of experimental transition-state data. \textit{Second}, although transition states provide critical information connecting enzyme-specific catalytic environments with product formation, how to exploit such process-level knowledge in downstream tasks remains unclear.

To address these challenges, we propose \method, which uses transition-state and reaction-path information as process-level supervision for enzyme-conditioned prediction. To model the reaction process connecting reactants and products, \method introduces Process-Corrected Residual Diffusion, which jointly trains a transition-state predictor and a path-guided Corrector. Additionally, energy-based process supervision constructed from computational \rev{transition-state references} and their associated reaction paths addresses the scarcity of experimental annotations \citep{peters2004growingstring,bannwarth2019gfn2xtb}. To support downstream prediction, \method transfers the learned reaction-aware representations and uses generated transition states to guide product generation and TS-supervised representations for enzyme compatibility ranking. In summary, our main contributions are as follows:

\begin{itemize}
    \item We investigate transition-aware generative modeling of enzymatic reaction processes
    through explicit transition-state \rev{geometry} generation from the enzyme and reactants.
    \item We propose \method, which combines pairwise enzyme--reactant interactions
    with energy-based process supervision to generate \rev{computational transition-state references} with Corrector refinement, and transfers process knowledge in
    task-specific forms to product generation and enzyme compatibility ranking.
    \item Extensive experiments demonstrate the effectiveness of \method
    in \rev{computational} transition-state generation, product generation, and enzyme
    compatibility ranking, with ablations validating the benefits of
    process supervision and transition-state evidence.
\end{itemize}

\section{Preliminaries}
\label{sec:problem}

This section introduces transition states, preliminary experiments, and enzymatic reaction modeling.


\subsection{Transition States in Enzyme-Catalyzed Reactions}
\label{subsec:reaction-preliminaries}

\noindent\textbf{Enzyme-Catalyzed Reaction Processes.}
An enzyme $\enzyme$ catalyzes the conversion of molecular input $\reactants$
(reactants and reagents) into products $\product$. In
Fig.~\ref{fig:transition-state-motivation} (bottom), the enzyme first recognizes
and binds substrates, which then adopt a reactive arrangement and pass through
a transition state to form products. Within this enzyme-specific catalytic
environment, the spatial arrangement and physicochemical properties of active-
and binding-site residues constrain substrate positioning and molecular
interactions, contributing to catalytic specificity~\citep{cui2025ezspecificity}.

\noindent\textbf{Transition States in Enzyme-Catalyzed Reactions.}
A transition state $\mathcal{T}$ is a transient, high-energy configuration
along the conversion of $\reactants$ to $\product$. Its geometry and electronic
structure reflect the extent of bond breaking and formation and the associated
charge redistribution~\citep{schramm2011enzymatic}. In
Fig.~\ref{fig:transition-state-motivation} (top), interactions in the catalytic
environment of $\enzyme$ preferentially stabilize $\mathcal{T}$ relative to
$\reactants$, lowering the activation free-energy barrier $\Delta G^\ddagger$
and facilitating the reaction~\citep{fried2014electricfields}. Differential
stabilization of competing transition states can favor particular pathways and
products, contributing to catalytic selectivity~\citep{ohashi2020alderene}.
Transition-state information thus links enzyme-specific catalytic environments
to the chemical changes underlying product formation.


\subsection{Limitations of Generative Models in Enzymic Reaction Processes}
\label{subsec:preliminary-experiments}

Existing methods commonly formulate enzyme-conditioned product prediction as an
endpoint mapping $f:(\enzyme,\reactants)\mapsto\product$
\citep{wang2026metareact,kim2025cypmap}.
However, these models may primarily learn reactant-product associations
without capturing the enzyme-mediated catalytic mechanism.
We conduct the following experiments to demonstrate the limitations of representative existing methods in modeling enzyme-catalyzed reaction processes.
\begin{itemize}
    \item \textbf{Sensitivity to Input Enzymes:}
A model that overfits reactant-product associations may be insensitive
to enzyme inputs. In contrast, a model that captures the enzyme's role
in catalysis should produce predictions that reflect enzyme-dependent
differences in reaction outcomes. We therefore replace the input enzyme
and measure the fraction of unchanged product predictions.\item \textbf{Enzyme Discrimination:}
A generative model that captures the enzyme's role in the reaction process
should assign higher conditional probabilities
$p(\product\mid\enzyme,\reactants)$ to enzymes compatible with the observed
reactant-to-product transformation. Given the reactants and target product,
we rank candidate enzymes by these probabilities and evaluate Top-1 accuracy,
defined as the fraction of reactions for which an annotated enzyme ranks first.
\end{itemize}

\begingroup
\setlength{\columnsep}{6pt}
\setlength{\intextsep}{0pt}
\begin{wrapfigure}[10]{r}{0.32\textwidth}
    \centering
    \includegraphics[width=\linewidth]{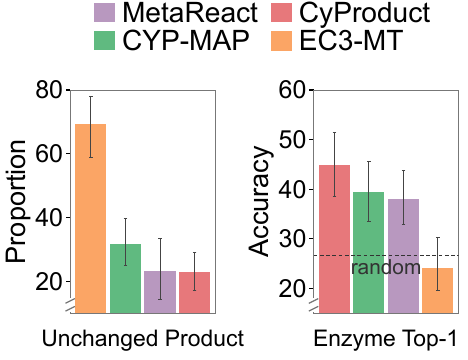}
    \captionsetup{font=diagnostic,skip=2pt}
    \caption{Enzyme-Swap Diagnostics.}
    \label{fig:fixed-target-ranking}
\end{wrapfigure}
We evaluate MetaReact, CYP-MAP, CyProduct, and EC3-MT
\citep{wang2026metareact,kim2025cypmap,tian2021cyproduct,schwaller2019moleculartransformer}
on reactions from the CYP-MAP benchmark~\citep{kim2025cypmap}. Detailed experimental settings are
provided in Appendix~\ref{app:enzyme-intervention}.
As shown in Fig.~\ref{fig:fixed-target-ranking}, we make two observations:
(\textbf{i}) Replacing the enzyme leaves the predicted product unchanged in at least
20\% of cases across all four models, exceeding 60\% for EC3-MT.
(\textbf{ii}) Given the reactants and target product, all four models rank a matched
enzyme first in fewer than 50\% of cases, with EC3-MT close to the random guess.
These observations indicate limitations of existing generative models in capturing enzyme-catalyzed reaction processes.
\par
\endgroup

\subsection{Problem Definition}
\label{subsec:problem-definition}

\noindent\textbf{Notations.}
An enzyme with $l$ residues is represented as
$\mathcal{E}=(\mathbf{Q},\mathbf{X},\mathbf{a})$, where
$\mathbf{Q}\in\mathbb{R}^{l\times d_E}$ denotes residue features,
$\mathbf{X}\in\mathbb{R}^{l\times 3}$ denotes C$\alpha$ coordinates,
and $\mathbf{a}\in\{0,1\}^{l}$ indicates active- and binding-site
residues.
A reactant-side input with $n$ atoms is represented as
$\mathcal{R}=(\mathbf{q},\mathbf{x},\mathbf{s}^{R})$, where
$\mathbf{q}\in\mathbb{R}^{n\times d_R}$ and
$\mathbf{x}\in\mathbb{R}^{n\times 3}$ denote atom features and
coordinates, respectively, and
$\mathbf{s}^{R}=(s_1^R,\ldots,s_{L_R}^R)$ is the reactant-side SMILES
token sequence containing the reactants and any recorded reagents.
A \rev{computational transition-state reference} is denoted by $\mathcal{T}$ and represented by its atom-pair distance matrix
$D^{TS}\in\mathbb{R}^{n\times n}$. Following prior works on
reaction product generation~\citep{schwaller2019moleculartransformer,tu2022graph2smiles,sagawa2025reactiont5}, we represent the product $\mathcal{P}$ by the SMILES tokens
$\mathbf{s}^{P}=(s_1^P,\ldots,s_{L_P}^P)$.
For example, the product aspirin is represented as \texttt{CC(=O)Oc1ccccc1C(=O)O}. 

\begin{problem}
Given an enzyme $\mathcal{E}$ and reactants $\mathcal{R}$,
transition-aware generative modeling of enzymatic reaction processes
aims to learn the following conditional distribution
\begin{equation}
    p_{\phi,\theta}(\mathcal{P},\mathcal{T}\mid\mathcal{E},\mathcal{R})
    =
    p_{\phi}(\mathcal{T}\mid\mathcal{E},\mathcal{R})
    \,p_{\theta}(\mathcal{P}\mid\mathcal{E},\mathcal{R},\mathcal{T}).
    \label{eq:transition-aware-generation}
\end{equation}
where $p_{\phi}$ models   transition-state generation conditioned on the enzyme \rev{and reactants,} and
$p_{\theta}$ models product generation conditioned on the enzyme, reactants,
and transition state. 
\end{problem}


\begin{figure}[t]
    \centering
    \includegraphics[width=0.98\textwidth]{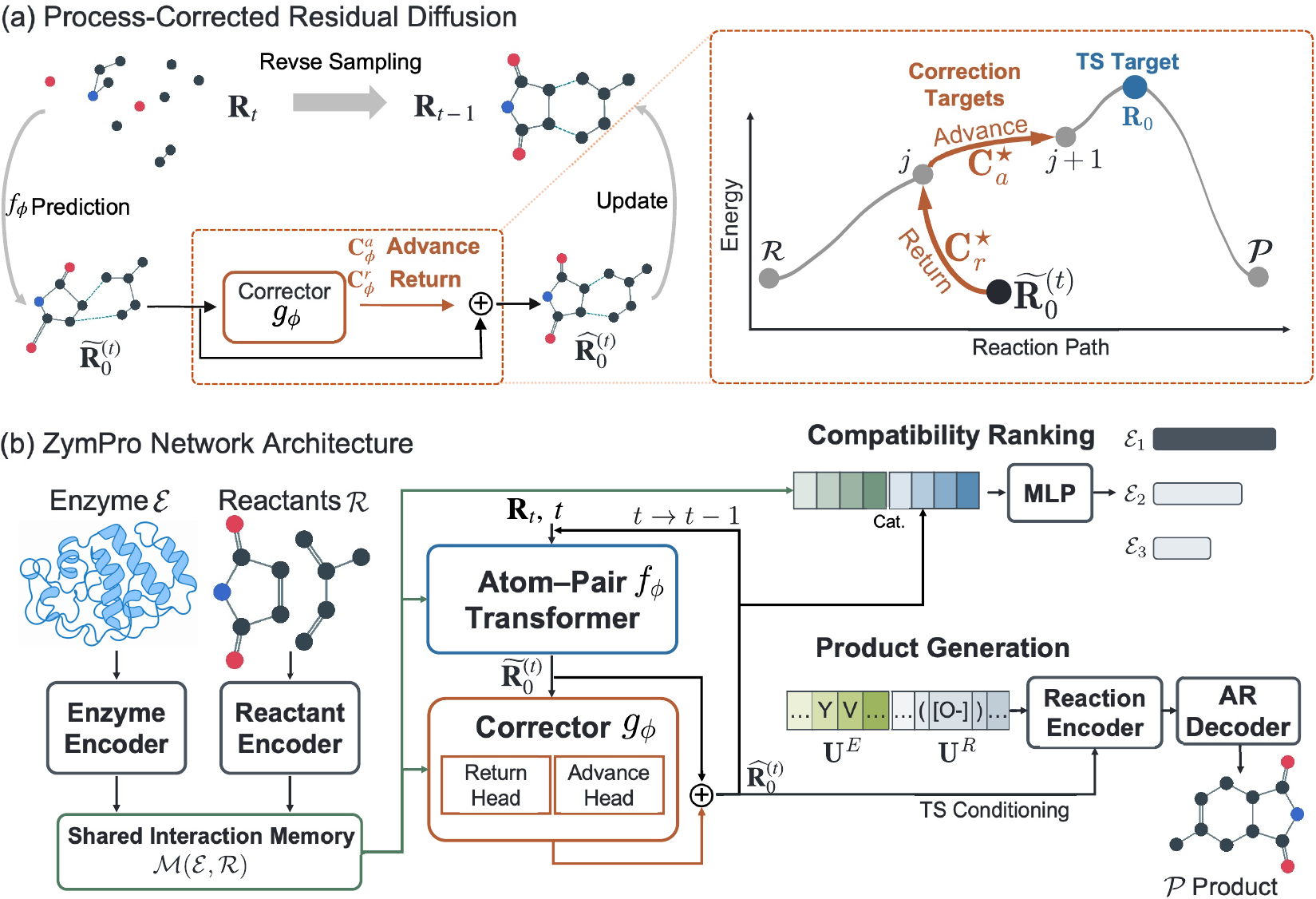}
    \vskip -1 em
    \caption{Overview of \method. (a) Process-corrected diffusion supervised with transition-state and correction targets. Structures schematically depict reactant distances with added residuals. (b) Network architecture combining encoding, transition-state generation, and downstream tasks. }
    \vskip -1 em
    \label{fig:method-overview}
\end{figure}

\section{Methodology}
\label{sec:methodology}


As illustrated in Fig.~\ref{fig:method-overview}, \method explicitly models enzyme-dependent \rev{transition-state references} for downstream prediction. Two technical challenges need to be addressed: (i) how to learn transition state generation conditioned on the enzyme without experimental transition-state annotations, and (ii) how to exploit the learned process knowledge for product generation and enzyme compatibility ranking. To address these challenges, \method introduces Process-Corrected Residual Diffusion for transition-state generation. Additionally, energy-based process supervision from computational transition states and reaction paths addresses the scarcity of experimental transition-state annotations. To support downstream prediction, the learned reaction-aware representations and generated transition states then guide product generation and enzyme compatibility ranking.

\subsection{Transition-State Generation under Energy-Based Process Supervision}
\label{subsec:ts-modeling}
\label{subsec:condition-encoder}

With limited experimental transition-state annotations, we introduce energy-based process supervision from computationally constructed reaction paths. This supervision guides the training and correction of the enzyme-conditioned diffusion model to learn enzyme-conditioned reaction geometry from computational paths. We next describe the construction of this supervision and the framework for transition-state generation.

\noindent\textbf{Construction of Energy-Based Process Supervision.}
To address the scarcity of experimental transition-state annotations, we construct computational reaction paths connecting reactants and products.
For each reaction \(i\), FlowDock \citep{morehead2025flowdock} predicts both endpoint poses in the enzyme pocket, which are aligned to a common atom order.
Double-ended molecularGSM \citep{peters2004growingstring,zimmerman2013reliable} grows the path inward from these endpoints, initializing intermediate configurations \(\mathbf{X}_i^{(k)}\).
GFN2-xTB \citep{bannwarth2019gfn2xtb} supplies energies and gradients to refine the reaction path, illustrated locally by
\begin{equation}
    \mathbf{X}_i^{(k)} \leftarrow \mathbf{X}_i^{(k)}
    -\eta\,\operatorname{Proj}_{\perp\tau_{i,k}}
    \left[\nabla_{\mathbf{X}} E_{\mathrm{xTB}}\!\left(\mathbf{X}_i^{(k)}\right)\right],
\label{eq:path-derived-ts-target}
\end{equation}
where \(E_{\mathrm{xTB}}(\mathbf{X})\) is the joint energy of the reacting molecules and active-site context pocket; \(\eta\) is a step size, and the projection retains gradients perpendicular to the path tangent \(\tau_{i,k}\).

After optimization and validity filtering, we obtain the ordered reaction frames and select the highest-energy internal frame as the approximate transition-state target (Appendix~\ref{app:ts-construction}):
\begin{equation}
    \Gamma_i=\left(\mathbf{X}_i^{(0)},\mathbf{X}_i^{(1)},\ldots,\mathbf{X}_i^{(K)}\right),\quad
    \mathbf{X}_i^{TS}=\underset{\mathbf{X}\in\{\mathbf{X}_i^{(1)},\ldots,\mathbf{X}_i^{(K-1)}\}}{\arg\max} E_{\mathrm{xTB}}(\mathbf{X}),
\label{eq:reaction-frame-sequence}
\end{equation}
where \(\mathbf{X}_i^{(k)}\) contains the atomic coordinates of frame \(k\), with reactant and product endpoints at \(k=0\) and \(k=K\).
The selected target supervises denoising, while intermediate frames supervise path correction.


\noindent\textbf{Process-Corrected Residual Diffusion.}
We parameterize the transition-state generator
$p_\phi(\mathcal T\mid\mathcal E,\mathcal R)$ in
Eq.~\ref{eq:transition-aware-generation} using residual diffusion conditioned
on the enzyme and reactants. \rev{To express geometric changes relative to the
reactant, we model the clean residual}
$\mathbf{R}_0=(\mathbf{D}^{TS}-\mathbf{D}^R)/s_\Delta$, where $\mathbf{D}^R$ and $\mathbf{D}^{TS}$ are the reactant and
transition-state distance matrices, and $s_\Delta$ is a fixed scale.
The forward process adds Gaussian noise:
\begin{equation}
\mathbf{R}_t=\sqrt{\bar\alpha_t}\,\mathbf{R}_0+\sqrt{1-\bar\alpha_t}\,\boldsymbol{\epsilon},
\qquad
\boldsymbol{\epsilon}\sim\mathcal N(0,\mathbf{I}),
\qquad
\bar\alpha_t=\prod_{u=1}^{t}(1-\beta_u),
\label{eq:ts-forward-diffusion}
\end{equation}
where $\{\beta_t\}$ is a fixed variance schedule. Noise is applied to valid
atom pairs while preserving symmetry and a zero diagonal.

For reverse sampling, we adopt an $x_0$-prediction parameterization
\citep{salimans2022progressive}, directly estimating $\mathbf{R}_0$ from $\mathbf{R}_t$.
However, these intermediate estimates may deviate from the reaction path
despite receiving endpoint supervision. We therefore use the energy-based
process frames $\Gamma_i$ in Eq.~(3) to supervise a Corrector that refines
each clean prediction. It learns a return displacement toward the reaction
path and an advance displacement along it toward the transition state (Fig.~\ref{fig:method-overview}a): 
\begin{equation}
\widetilde{\mathbf{R}}_0^{(t)}=f_\phi(\mathbf{R}_t,t;\mathcal M),
\quad
(\mathbf{C}_\phi^r,\mathbf{C}_\phi^a)=g_\phi(\widetilde{\mathbf{R}}_0^{(t)},t;\mathcal M),
\quad
\widehat{\mathbf{R}}_0^{(t)}=\widetilde{\mathbf{R}}_0^{(t)}+\mathbf{C}_\phi^r+\mathbf{C}_\phi^a.
\label{eq:ts-process-correction}
\end{equation}
Here, $\mathcal M=\mathcal M(\mathcal E,\mathcal R)$ encodes the enzyme
and reactants, and $\mathbf{C}_\phi^r,\mathbf{C}_\phi^a$ are bounded corrections in
residual-distance space. The corrected prediction determines the noise remaining in $\mathbf{R}_t$.
Following deterministic DDIM sampling
\citep{song2021ddim}, we combine
this prediction with the inferred noise rescaled to the next timestep:
\begin{equation}
\mathbf{R}_{t-1}
=\sqrt{\bar\alpha_{t-1}}\,\widehat{\mathbf{R}}_0^{(t)}
+\sqrt{\frac{1-\bar\alpha_{t-1}}{1-\bar\alpha_t}}
\left(\mathbf{R}_t-\sqrt{\bar\alpha_t}\,\widehat{\mathbf{R}}_0^{(t)}\right).
\label{eq:ts-reverse-diffusion}
\end{equation}
For brevity, $t-1$ denotes the next step in the reverse sampling sequence,
with coefficients evaluated at the corresponding scheduled timesteps.
Starting from Gaussian noise, repeated updates yield the final clean
prediction $\widehat{\mathbf{R}}_0$, giving
$\widehat{\mathbf{D}}^{TS}=\mathbf{D}^R+s_\Delta\widehat{\mathbf{R}}_0$.

\noindent\textbf{Network Architecture.}
To incorporate the catalytic environment, prediction and correction share
an enzyme--reactant interaction memory $\mathcal M$
(Fig.~\ref{fig:method-overview}). It combines atom, residue, and pair features
from Uni-Mol2~\citep{ji2024unimol2} and UniZyme~\citep{unizyme2025}, which encode reactant geometry and enzyme
sequence--structure information. Conditioned on $\mathcal M$
and timestep $t$, an atom--pair Transformer $f_\phi$ maps $\mathbf R_t$ to
the clean residual $\widetilde{\mathbf R}_0^{(t)}$. The Corrector $g_\phi$
uses this estimate and the same conditions to predict return and advance
corrections through two branches.

\noindent\textbf{Learning Objective.}
We construct endpoint and correction targets from the reaction frames
$\Gamma_i$ in Eq.~\eqref{eq:reaction-frame-sequence}. We convert each frame $\mathbf{X}_i^{(k)}\in\Gamma_i$ into residual
distances using $(\mathbf{D}(\mathbf{X}_i^{(k)})-\mathbf{D}_i^R)/s_\Delta$, where $\mathbf{D}(\cdot)$ computes
pairwise distances. The selected frame $\mathbf{X}_i^{TS}$ defines $\mathbf{R}_0$.
We interpolate these residual frames in reaction order and find the
position closest to $\widetilde{\mathbf{R}}_0^{(t)}$, denoted by $\mathbf{R}_\Gamma^{(j)}$.
Together with the next position toward the transition state,
$\mathbf{R}_\Gamma^{(j+1)}$, it defines the correction targets:
\begin{equation}
\mathbf{C}_r^\star=\mathbf{R}_\Gamma^{(j)}-\widetilde{\mathbf{R}}_0^{(t)},
\qquad
\mathbf{C}_a^\star=\mathbf{R}_\Gamma^{(j+1)}-\mathbf{R}_\Gamma^{(j)}.
\label{eq:ts-correction-targets}
\end{equation}
We jointly train the predictor and Corrector with
\begin{equation}
\mathcal L_{TS}
=\mathbb E_{i,t,\boldsymbol{\epsilon}}\!\left[
\left\|\widehat{\mathbf{R}}_0^{(t)}-\mathbf{R}_0\right\|_F^2
+\lambda_c\bigl(
\ell(\mathbf{C}_\phi^r,\mathbf{C}_r^\star)+\ell(\mathbf{C}_\phi^a,\mathbf{C}_a^\star)
\bigr)
+\mathcal L_{\mathrm{aux}}
\right],
\label{eq:ts-training-objective}
\end{equation}
where $\ell$ is a robust regression loss and
$\mathcal L_{\mathrm{aux}}$ collects structural and energy-profile
regularizers. Correction targets are detached during training,
with zero advance at the transition state.
Reference frames are not required at inference.

\subsection{Product Generation Conditioned on Transition States}
\label{subsec:product-generation}

We model $p_\theta(\mathcal P\mid\mathcal E,\mathcal R,\mathcal T)$ in
Eq.~\ref{eq:transition-aware-generation} using a Transformer encoder--decoder.
To guide product generation with reaction geometry, we incorporate the
predicted TS distances and their changes from the reactants as pairwise
attention biases.
Formally, let $\widehat{\mathbf D}^{TS}$ represent the transition state
$\widehat{\mathcal T}$ generated in Section~\ref{subsec:ts-modeling}.
We construct the attention bias as
\begin{equation}
\mathbf B^{TS}
=\operatorname{MLP}_{\mathrm{abs}}\!\left(
\mathbf W\,\operatorname{RBF}(\widehat{\mathbf D}^{TS})\,\mathbf W^\top
\right)
+\operatorname{MLP}_{\mathrm{rel}}\!\left(
\mathbf W\,\operatorname{RBF}(\widehat{\mathbf D}^{TS}-\mathbf D^R)\,\mathbf W^\top
\right),
\label{eq:product-ts-bias}
\end{equation}
where $\operatorname{RBF}$ denotes Gaussian basis expansion and $\mathbf W$
is the normalized token--atom alignment matrix, applied to each feature
channel to map atom-pair features to reactant token pairs. The two MLPs
convert absolute-distance and distance-change features into additive
attention biases.

Given reactant token embeddings $\mathbf U^R$ and selected enzyme residue
representations $\mathbf U^E$, product generation is formulated as
\begin{equation}
\mathbf H_{\mathrm{enc}}=f_\theta(\mathbf U^R,\mathbf U^E;\mathbf B^{TS}),
\quad
p_\theta(\mathcal P\mid\mathcal E,\mathcal R,\widehat{\mathcal T})
=\prod_{\ell=1}^{L_P}
p_\theta(s_\ell^P\mid\mathbf s_{<\ell}^P,\mathbf H_{\mathrm{enc}}).
\label{eq:product-generation}
\end{equation}
Here, $f_\theta$ jointly encodes reactant tokens and catalytic-site and pocket
residues, with $\mathbf B^{TS}$ added to self-attention logits between reactant
tokens. The decoder cross-attends to $\mathbf H_{\mathrm{enc}}$ to generate
the product SMILES sequence, where $s_\ell^P$ is its $\ell$-th token and $L_P$
is its length. We train the model by minimizing the following objective function
\begin{equation}
\mathcal L_P
=-\sum_{\ell=1}^{L_P}
\log p_\theta(s_\ell^P\mid\mathbf s_{<\ell}^P,\mathbf H_{\mathrm{enc}}).
\label{eq:product-training-objective}
\end{equation}
The product encoder and decoder are pretrained on USPTO-MIT
\citep{schwaller2019moleculartransformer} and fine-tuned on EnzymeMap with
enzyme and TS conditioning, while the interaction encoder and TS generator
remain frozen. \rev{Combining absolute TS distances with reactant-relative distance
changes allows the attention bias to encode both the predicted spatial
configuration and its structural changes relative to the reactants.}
Appendix~\ref{app:task-transfer} provides implementation details.

\subsection{Enzyme Compatibility Ranking with Transition-State Evidence}
\label{subsec:reaction-discriminator}

Enzyme--reactant interactions characterize the initial complex, while
\rev{transition-state representations} provide complementary evidence about the
reaction process. We therefore augment enzyme--reactant scoring
$s(\mathcal E,\mathcal R)$ with \rev{transition-state process evidence
$\widehat{\mathcal T}$} extracted by one denoising and correction step at the
reactant anchor \rev{(Eq.~\eqref{eq:ts-process-correction}), substantially reducing
inference time by avoiding full multi-step generation for each candidate enzyme
(Appendix~\ref{app:computational-cost}, Table~\ref{tab:rebuttal-ts-cost})}.
We reuse the enzyme and reactant representations $\mathbf H_E,\mathbf H_R$
from Section~\ref{subsec:ts-modeling} \rev{along with $\widehat{\mathcal T}$, which summarizes single-step
atom and pair feature updates, residual predictions, and their corrections}.
An MLP-based scorer combines their pooled features to compute the compatibility score:
\begin{equation}
s(\mathcal E,\mathcal R,\widehat{\mathcal T})
=\sigma\!\left(
\operatorname{MLP}(\mathbf H_E,\mathbf H_R,\widehat{\mathcal T})
\right),
\label{eq:compatibility-scoring}
\end{equation}
where $\sigma$ is sigmoid and $\operatorname{MLP}$ sums direct and
transition-state scores. For fixed
reactants, candidate enzymes are ranked by compatibility score.
\rev{Appendices~\ref{app:task-transfer} and~\ref{app:additional-ablations} detail feature extraction, training, and single-step state analysis.}

\section{Experiments}
\label{sec:experiments}
\begingroup
\setlength{\textfloatsep}{10pt plus 2pt minus 2pt}
\setlength{\floatsep}{6pt plus 2pt minus 1pt}
\setlength{\intextsep}{6pt plus 2pt minus 1pt}
\setlength{\abovecaptionskip}{4pt}
\raggedbottom

In this section, we conduct experiments to answer the following research questions:
\begin{itemize}
    \item \textbf{RQ1:} How well does \method rank candidate enzymes under the rule-disjoint setting?
    \item \textbf{RQ2:} How accurately does \method generate products under the product-disjoint setting?
    \item \textbf{RQ3:} Does process-corrected generation follow the reaction process captured by computational reference paths?
\end{itemize}

\Needspace{5\baselineskip}
\subsection{Experimental Setup}
\label{subsec:experimental-setup}
\begingroup
\setlength{\columnsep}{6pt}
\setlength{\intextsep}{0pt}
\noindent
\begin{wraptable}[8]{r}{0.44\textwidth}
    \vspace{-3pt}
    \centering
    \captionsetup{font=small,skip=3pt}
    \caption{Task-specific dataset statistics.}
    \label{tab:dataset-statistics}
    \includegraphics[width=\linewidth]{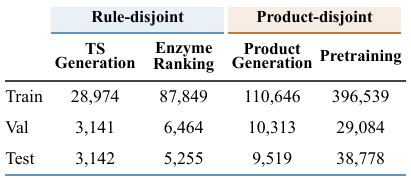}
\end{wraptable}
\noindent\textbf{Dataset.}
We use EnzymeMap \citep{heid2023enzymemap} as the source of enzymatic
reactions and enzyme annotations. The processed records cover 491 valid
reaction rules and form the basis of our enzyme compatibility ranking and
product generation datasets. To provide supervision for transition-state
generation, we additionally compute reaction paths and transition-state
targets for eligible reactions, following Section~\ref{subsec:ts-modeling}.
For compatibility ranking, we construct negative pairs by replacing the
original enzyme \rev{with unannotated alternatives} through EC-stratified sampling
\rev{after excluding all known positive pairs} (Appendix~\ref{app:leakage-control}).
We also use USPTO-MIT \citep{schwaller2019moleculartransformer} as a broader
reaction-SMILES corpus to pretrain the product model before fine-tuning it
on EnzymeMap.
\par
\endgroup

\noindent\textbf{Evaluation.}
We evaluate generalization to unseen reaction rules and products under two settings. Table~\ref{tab:dataset-statistics} reports the final training, validation, and test set sizes after task-specific filtering. Dataset construction and leakage controls are detailed in Appendix~\ref{app:leakage-control}.
\begin{itemize}
    \item \textbf{Rule-Disjoint Setting:} We group reactions by rule for
    transition-state generation and enzyme compatibility ranking, so validation/test rules
    are absent from training. Shared records retain the same rule-disjoint assignment across transition-state generation and ranking. The training, validation, and test splits cover 178, 84, and 75 rules for compatibility ranking and 168, 100, and 108 rules for transition-state generation.
\rev{Furthermore, an overlap audit confirms that the ranking test set shares
zero complete canonical reactants and zero observed enzyme--reactant pairs
with the training set (Appendix~\ref{app:leakage-control}).}

    \item \textbf{Product-Disjoint Setting:} We split reactions into training, validation, and test sets with no
overlap in products, covering 57, 33, and 34 EC families (L2). Products are canonicalized while preserving
stereochemistry and all product components. Reactions whose
products appear in the EnzymeMap validation or test set are excluded
from USPTO-MIT pretraining.
\rev{While reaction rules may overlap with TS training, the two splits share
zero reaction records or products, and \method maintains consistent accuracy
on both rule-seen and rule-unseen subsets (Appendix~\ref{app:leakage-control}).}
    
    \item \textbf{Evaluation Metrics:} For enzyme compatibility ranking, we report candidate ranking metrics
    (\textbf{Top-1}, \textbf{MRR}, \textbf{Hits@2}), pair-level discrimination
    metrics (\textbf{ROC-AUC}, \textbf{PR-AUC}), and early-retrieval metrics
    (\textbf{BEDROC} with $\alpha=85,20$ and \textbf{EF} at 5\% and 10\%)
    \citep{truchon2007bedroc}.
    Product generation is assessed using \textbf{Top-1},
    \textbf{Top-3}, and \textbf{Top-5} exact-match accuracy.
\end{itemize}

\noindent\textbf{Baseline Methods.}
We compare seven enzyme-reaction models covering embedding similarity,
feature fusion, and cross-attention (Table~\ref{tab:discriminator-main}),
and seven product generators covering sequence-to-sequence,
graph-to-sequence, and graph generation (Table~\ref{tab:product-main}).
For compatibility ranking, baselines requiring product inputs are
adapted to use only reactants and enzymes.
Task-specific adaptations and additional evaluation of transition-state
generation are detailed in
Appendices~\ref{app:baseline-reproduction},
\ref{app:product-baseline-adaptations}, and
\ref{app:ts-intrinsic-evaluation}.

\noindent\textbf{Implementation Details.}
The transition-state generator uses 25-step DDIM sampling over a
1,000-step diffusion schedule and remains frozen downstream.
Compatibility ranking extracts evidence using one denoising operation followed
by one correction operation and trains a randomly initialized MLP.
We select checkpoints on validation data; implementation details are in
Appendices~\ref{app:model-implementation} and~\ref{app:task-transfer}.
\rev{Appendices~\ref{app:computational-cost} and~\ref{app:prediction-stability}
detail computational costs and repeated-inference stability.}

\begin{table}[h]
\centering
\caption{Enzyme compatibility ranking on 5,255 groups of reactions}
\label{tab:discriminator-main}
\fontsize{7.5}{10}\selectfont
\renewcommand{\arraystretch}{1.0}
\setlength{\tabcolsep}{1.1pt}
\begin{tabular*}{\columnwidth}{@{\extracolsep{\fill}}l*{9}{c}@{}}
\toprule
Model & Top-1 & MRR & Hits@2 & ROC-AUC & PR-AUC & $\mathrm{B}_{85}$ & $\mathrm{B}_{20}$ & EF$_{0.05}$ & EF$_{0.1}$ \\
\midrule
CLIPZyme~\citep{mikhael2024clipzyme} & \(39.49_{1.27}\) & \(63.74_{0.73}\) & \(69.59_{1.30}\) & \(65.37_{1.03}\) & \(37.05_{1.65}\) & \(51.54_{2.36}\) & \(43.42_{1.94}\) & \(1.75_{0.11}\) & \(1.65_{0.09}\) \\
ReactZyme~\citep{hua2024reactzyme} & \(47.92_{1.30}\) & \(68.06_{0.82}\) & \(70.82_{1.13}\) & \(65.81_{0.98}\) & \(40.59_{1.76}\) & \(60.01_{2.55}\) & \(52.03_{2.03}\) & \(2.30_{0.11}\) & \(1.94_{0.09}\) \\
EnzRank~\citep{upadhyay2023enzrank} & \(36.60_{1.23}\) & \(61.43_{0.87}\) & \(66.38_{1.30}\) & \(62.05_{0.92}\) & \(34.08_{1.56}\) & \(46.21_{2.82}\) & \(41.02_{1.90}\) & \(1.74_{0.12}\) & \(1.59_{0.08}\) \\
FusionESP~\citep{du2025fusionesp} & \(\secondresult{54.00}_{1.34}\) & \(\secondresult{71.95}_{0.84}\) & \(\secondresult{75.76}_{1.18}\) & \(68.65_{1.02}\) & \(\secondresult{50.68}_{1.78}\) & \(\secondresult{81.96}_{1.92}\) & \(\secondresult{67.19}_{1.85}\) & \(\secondresult{2.97}_{0.12}\) & \(\secondresult{2.46}_{0.09}\) \\
ESP~\citep{kroll2023esp} & \(44.35_{1.42}\) & \(67.19_{0.84}\) & \(73.49_{1.13}\) & \(63.86_{0.90}\) & \(34.47_{1.50}\) & \(47.29_{2.74}\) & \(39.31_{1.77}\) & \(1.56_{0.12}\) & \(1.54_{0.09}\) \\
ProSmith~\citep{kroll2024prosmith} & \(51.66_{1.19}\) & \(71.03_{0.82}\) & \(75.45_{1.04}\) & \(\secondresult{72.25}_{0.94}\) & \(44.15_{1.59}\) & \(58.50_{2.62}\) & \(58.27_{1.79}\) & \(2.34_{0.12}\) & \(2.34_{0.09}\) \\
EZSpecificity~\citep{cui2025ezspecificity} & \(51.56_{1.30}\) & \(70.73_{0.78}\) & \(74.72_{1.22}\) & \(70.59_{0.99}\) & \(46.53_{1.66}\) & \(56.99_{2.61}\) & \(59.13_{1.87}\) & \(2.56_{0.13}\) & \(2.35_{0.08}\) \\
\textbf{\method} & \(\bestresult{65.11_{1.25}}\) & \(\bestresult{79.80_{0.79}}\) & \(\bestresult{85.16_{0.96}}\) & \(\bestresult{81.58_{0.90}}\) & \(\bestresult{62.88_{1.76}}\) & \(\bestresult{86.60_{2.07}}\) & \(\bestresult{76.91_{1.69}}\) & \(\bestresult{3.25_{0.09}}\) & \(\bestresult{3.09_{0.07}}\) \\
\bottomrule
\end{tabular*}
\end{table}

\Needspace{5\baselineskip}
\subsection{Enzyme Compatibility Ranking}
\label{subsec:rq1-discriminator}

\begingroup
\setlength{\columnsep}{6pt}
\setlength{\intextsep}{2pt}
\begin{wrapfigure}[11]{r}{0.56\textwidth}
    \centering
    \includegraphics[width=\linewidth]{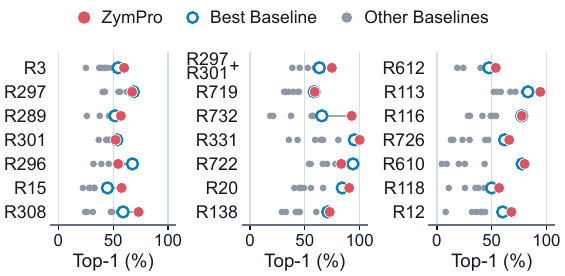}
    \captionsetup{font=footnotesize,skip=0pt}
    \caption{Top-1 scores across 21 reaction rule classes.}
    \label{fig:subclass-compatibility}
\end{wrapfigure}
To answer \textbf{RQ1}, we compare \method with seven enzyme-reaction
baselines under the rule-disjoint setting, using identical data splits. Table~\ref{tab:discriminator-main} reports
overall ranking performance. Figure~\ref{fig:subclass-compatibility} compares
\method with the strongest baseline in each of 21 reaction rule classes
containing at least 20 reactions.
\method outperforms the strongest baseline in 16 of the 21 classes.
In Table~\ref{tab:discriminator-main}, \method performs best on all nine
metrics, with Top-1 of 65.11\% versus FusionESP's 54.00\%.
Its ROC-AUC is 81.58\% versus ProSmith's 72.25\%, and PR-AUC is
62.88\% versus FusionESP's 50.68\%, indicating better discrimination between
enzyme-reactant pairs. Its BEDROC$_{85}$ of 86.60\%
and EF$_{0.05}$ of 3.25 further indicate that compatible pairs are
concentrated near the top of the ranked list.
Higher MRR and Hits@2 also indicate accurate enzyme selection from
candidate groups under unseen reaction rules.
\par
\endgroup

\begin{figure}[ht]
    \centering
    \includegraphics[width=\linewidth]{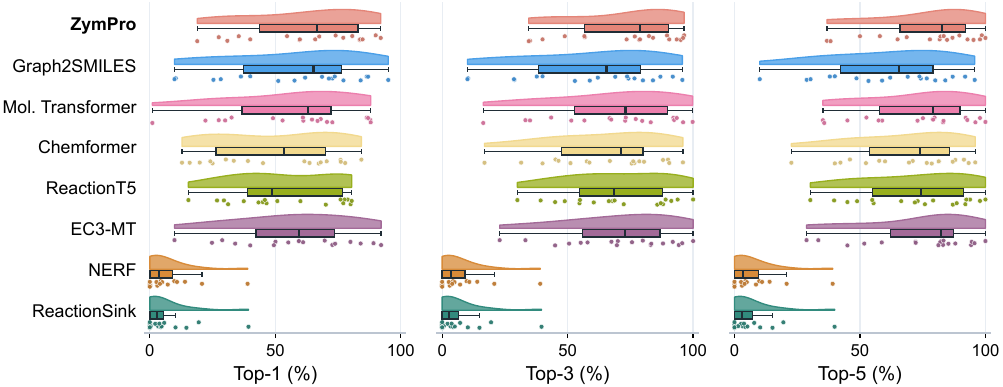}
    \captionsetup{skip=1pt}
    \caption{Exact-match accuracies for product generation across 18 EC classes.}
    \label{fig:subclass-product}
\end{figure}

\subsection{Product Generation}
\label{subsec:rq2-product}

\begingroup
\setlength{\columnsep}{6pt}
\setlength{\intextsep}{2pt}
\begin{wraptable}[10]{r}{0.62\textwidth}
\centering
\caption{Product generation on 9,519 reactions.}
\label{tab:product-main}
\fontsize{8}{9}\selectfont
\renewcommand{\arraystretch}{1.0}
\setlength{\tabcolsep}{1.2pt}
\begin{tabular}{@{}l@{\hspace{3pt}}r@{\hspace{4pt}}r@{\hspace{4pt}}r@{}}
\toprule
Model & Top-1 $\uparrow$ & Top-3 $\uparrow$ & Top-5 $\uparrow$ \\
\midrule
Graph2SMILES~\citep{tu2022graph2smiles} & \(\secondresult{49.30}_{1.05}\) & \(52.97_{1.05}\) & \(59.79_{1.06}\) \\
Mol. Transformer~\citep{schwaller2019moleculartransformer} & \(47.49_{1.05}\) & \(62.70_{1.03}\) & \(68.65_{0.99}\) \\
Chemformer~\citep{irwin2022chemformer} & \(42.58_{1.02}\) & \(62.29_{1.02}\) & \(68.19_{1.00}\) \\
ReactionT5~\citep{sagawa2025reactiont5} & \(45.02_{0.92}\) & \(64.63_{0.88}\) & \(68.58_{0.85}\) \\
EC3-MT~\citep{schwaller2019moleculartransformer} & \(47.22_{0.99}\) & \(\secondresult{65.02}_{0.96}\) & \(\secondresult{71.92}_{0.92}\) \\
NERF~\citep{bi2021nerf} & \(10.33_{0.55}\) & \(10.35_{0.55}\) & \(10.40_{0.55}\) \\
ReactionSink~\citep{meng2023reactionsink} & \(9.70_{0.56}\) & \(9.83_{0.57}\) & \(9.99_{0.57}\) \\
\textbf{\method} & \(\bestresult{53.17_{1.04}}\) & \(\bestresult{67.22_{0.98}}\) & \(\bestresult{72.44_{0.94}}\) \\
\bottomrule
\end{tabular}
\end{wraptable}

To answer \textbf{RQ2}, we compare \method with seven product generators
on 9,519 product-disjoint test reactions. All models are pretrained from
scratch on the same USPTO-MIT corpus and fine-tuned on the same data
split; Table~\ref{tab:product-main} summarizes the overall results, and
Figure~\ref{fig:subclass-product} shows the distributions of Top-1, Top-3, and
Top-5 accuracies across 18 EC (L2) classes with at least 20 reactions.
\method achieves the best Top-1 accuracy at 53.17\%, versus Graph2SMILES's
49.30\%. It also exceeds EC3-MT in Top-3 (67.22\% vs.\ 65.02\%) and
Top-5 (72.44\% vs.\ 71.92\%).
\rev{Notably, \method achieves high Top-1 accuracy in specific catalytic families
such as phosphorus-group transferases~\citep{fehlau2020modular} (83.81\%),
carbon--sulfur ligases~\citep{cossin2025engineering} (80.66\%),
and NADH/NADPH oxidoreductases (92.00\%), supporting its utility in prioritizing
candidate transformations (Appendix~\ref{app:category-performance}).}
\par
\endgroup

\subsection{Analysis of Process-Corrected Generation}
\label{subsec:rq3-trajectories}

To answer \textbf{RQ3}, Figure~\ref{fig:ts-trajectories} compares \method
with TSDiff~\citep{kim2024tsdiff} and
GoFlow~\citep{galustian2025goflow} for four representative reactions from unseen reaction
rules, with all model trajectories initialized at the same reactant geometry.
The plot shows two reaction-center distances: the breaking-bond distance on the horizontal axis and the forming-bond distance on the vertical axis. The highest-energy internal MolecularGSM images serve as path-derived TS references. In this projection, \method endpoints are closer
to the computational references than either baseline in all four cases.
The displayed \method paths generally track the computational reference paths
more closely than the baseline paths, with an overall decrease in forming-bond distance.
Appendix~\ref{app:reaction-trajectories} provides ten reaction schemes and baseline comparisons.
\rev{We additionally verify that \method substantially outperforms a reactant-copy
baseline ($\widehat D^{TS}=D^R$) in geometric accuracy
(Appendix~\ref{app:ts-intrinsic-evaluation}), exhibits enzyme-specific geometric
changes aligned with recorded bond rearrangements
(Appendix~\ref{app:enzyme-specific-geometry}), and achieves higher downstream
accuracy on reactions with lower reaction-center TS error
(Appendix~\ref{app:geometry-downstream-association}).}

\begin{figure}[!htbp]
    \centering
    \includegraphics[width=\linewidth]{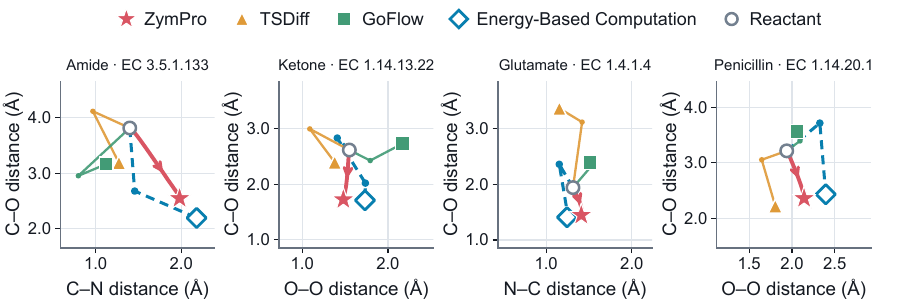}
    \caption{Reaction-center trajectories and TS predictions with shared reactant initialization.}
    \label{fig:ts-trajectories}
\end{figure}

\begin{figure}[htbp]
    \centering
    \captionsetup{skip=3pt}
    \captionsetup[subfigure]{font=footnotesize,skip=1pt}
    \begin{subfigure}[t]{0.32\linewidth}
        \includegraphics[width=\linewidth]{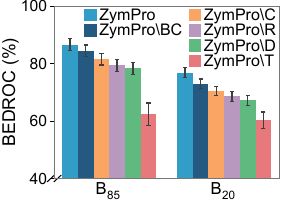}
        \caption{Compatibility}
    \end{subfigure}\hfill
    \begin{subfigure}[t]{0.32\linewidth}
        \includegraphics[width=\linewidth]{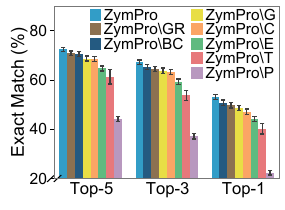}
        \caption{Product Prediction}
    \end{subfigure}\hfill
    \begin{subfigure}[t]{0.32\linewidth}
        \includegraphics[width=\linewidth]{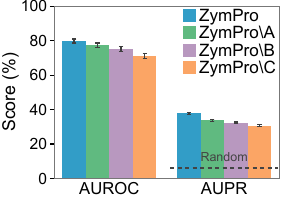}
        \caption{\rev{Bond Localization}}
    \end{subfigure}\vspace{-2pt}
    \caption{\rev{Ablations on enzyme compatibility ranking, product prediction,
    and bond localization.}}
    \label{fig:ablation-studies}
\end{figure}

\subsection{Ablation Studies}
\label{subsec:rq3-ts-conditioning}
We conduct ablation studies to examine the contributions of each component.
\mbox{\method\unskip\textbackslash T} replaces transition-state and path
supervision with product-endpoint diffusion.
\mbox{\method\unskip\textbackslash C},
\mbox{\method\unskip\textbackslash A}, and
\mbox{\method\unskip\textbackslash B} remove the entire Corrector, Advance
Correction, and Return Correction. For compatibility ranking,
\mbox{\method\unskip\textbackslash R} and
\mbox{\method\unskip\textbackslash D} remove transition-state evidence and
the direct enzyme-reactant evidence branch, respectively.
\mbox{\method\unskip\textbackslash G} removes TS geometry bias while retaining enzyme information.
\rev{\methodvariant{BC} removes TS generation,
using bond change labels only; \methodvariant{GR} replaces generated TS with reactant.}
Figure~\ref{fig:ablation-studies} summarizes the results. More details are provided in Appendix~\ref{app:ablation-results}.
We observe that:

\begin{itemize}
\item \mbox{\method\unskip\textbackslash T} underperforms the full model on
both downstream tasks, with compatibility BEDROC$_{85}$ decreasing from
86.60\% to 62.37\% and product Top-1 from 53.17\% to 40.28\%.
Removing only TS geometry bias (\mbox{\method\unskip\textbackslash G})
reduces product Top-1 to 48.55\%, supporting its contribution beyond enzyme information.

\item \mbox{\method\unskip\textbackslash R} and
\mbox{\method\unskip\textbackslash D} reduce compatibility ranking
performance, supporting the complementary roles of transition-state and
direct enzyme--reactant evidence in enzyme selection.

\item \rev{\methodvariant{C} reduces localization AUPR from 37.84\% to 30.68\%
and AUROC from 79.81\% to 71.24\%; \methodvariant{A} and \methodvariant{B}
also lower both metrics. These results support the Corrector's role in
identifying reaction centers.}

\item \rev{\methodvariant{BC} and \methodvariant{GR} reduce product Top-1
by 2.30 and 3.48 percentage points, and
\methodvariant{BC} also reduces ranking Top-1 by 3.90 points.
These results indicate the predictive value of process information beyond
bond-change labels and reactant geometry.}

\end{itemize}

\endgroup

\section{Related Work}
\label{sec:related-work}

\noindent\textbf{Transition-State Modeling.}
Classical transition-state search uses growing-string methods
\citep{peters2004growingstring,zimmerman2013reliable} and lower-cost energies
such as GFN2-xTB \citep{bannwarth2019gfn2xtb}. OA-ReactDiff jointly models
reactants, transition states, and products \citep{duan2023oareactdiff};
TSDiff and GoFlow use diffusion or flow matching
\citep{kim2024tsdiff,galustian2025goflow}; React-OT, TS-DFM,
SphereDiff-TS, and MolGEN explore transport, distance-based, reaction-center,
and joint-pathway formulations
\citep{duan2025reactot,luo2026tsdfm,zhao2026spherediffts,tuo2026molgen}. Most use
product information; \method generates transition states from
enzymes and reactants.

\noindent\textbf{Product Prediction and Enzyme Compatibility.}
Molecular Transformer, Chemformer, and ReactionT5
predict products
\citep{schwaller2019moleculartransformer,irwin2022chemformer,sagawa2025reactiont5};
Graph2SMILES uses graph-to-sequence decoding \citep{tu2022graph2smiles};
NERF, ReactionSink, and MEGAN redistribute electrons or edit graphs
\citep{bi2021nerf,meng2023reactionsink,sacha2021megan}.
ESP, ProSmith, EnzRank, FusionESP, and
EZSpecificity model enzyme compatibility
\citep{kroll2023esp,kroll2024prosmith,upadhyay2023enzrank,du2025fusionesp,cui2025ezspecificity}.
CLIPZyme uses pseudo-TS alignment
\citep{mikhael2024clipzyme}; ReactZyme uses multi-view retrieval
\citep{hua2024reactzyme}.

\section{Conclusion and Future Work}
\label{sec:conclusion}

\method combines pairwise enzyme-reactant interactions with
energy-based process supervision and a \rev{process-informed} corrector to generate
transition states. The generated structures condition product prediction,
while transition-state model states support enzyme compatibility ranking.
Experiments under rule- and product-disjoint settings demonstrate improvements
over the baselines, and ablations support the contribution of transition-state
supervision. Future work will explore higher-level
electronic structure calculations with explicit catalytic environments and
multiple reaction paths to improve transition-state fidelity and uncertainty
estimation. Prospective enzyme screening and experimental validation can assess enzyme
selection for desired transformations.

\subsection*{Acknowledgments}
This work was supported in part by the National Natural Science Foundation of China (NSFC) under Grant No. 62506316, the Prevention and Control of Emerging and Major Infectious Diseases-National Science and Technology Major Project (Grant No. 2026ZD01910200), the Guangdong Provincial Program under Grant No. 2025D03J0015, the Guangdong Basic and Applied Basic Research Foundation under Grant No. 2025A1515140107, and the Guangdong Provincial Key Laboratory of Frontier Basic Science for All-domain Intelligence (Grant No. 2026B1212010006). The findings in this paper do not necessarily reflect the views of the funding agencies.

\subsection*{AI use statement}

Generative AI tools were used to aid and polish writing, assist with literature
retrieval and discovery, and help draft portions of the manuscript. All
AI-assisted text and retrieved information were reviewed and verified by the
authors, who take responsibility for the final content of this work.

\subsection*{Reproducibility statement}

Appendix~\ref{app:additional-details} provides model and training details,
data preparation and split procedures, and evaluation protocols for \method
and the baselines. Code is available at
\url{https://github.com/Ao-LiChen/ZymPro}.

\bibliography{references}

@inproceedings{unizyme2025,
  title = {{UniZyme}: A Unified Protein Cleavage Site Predictor Enhanced with Enzyme Active-Site Knowledge},
  author = {Li, Chenao and Yan, Shuo and Dai, Enyan},
  booktitle = {Advances in Neural Information Processing Systems},
  volume = {38},
  pages = {18507--18535},
  year = {2025},
  doi = {10.52202/085713-0624},
  url = {https://proceedings.neurips.cc/paper_files/paper/2025/hash/1ac3030fc57850b0fb11dfe9d4880ad7-Abstract-Conference.html}
}

@inproceedings{ji2024unimol2,
  title = {Exploring Molecular Pretraining Model at Scale},
  author = {Ji, Xiaohong and Wang, Zhen and Gao, Zhifeng and Zheng, Hang and Zhang, Linfeng and Ke, Guolin and E, Weinan},
  booktitle = {Advances in Neural Information Processing Systems},
  volume = {37},
  pages = {46956--46978},
  year = {2024},
  doi = {10.52202/079017-1489},
  url = {https://proceedings.neurips.cc/paper_files/paper/2024/hash/53923bb44655a7defb31c7744c01b62b-Abstract-Conference.html}
}

@article{heid2023enzymemap,
  title = {{EnzymeMap}: Curation, Validation and Data-Driven Prediction of Enzymatic Reactions},
  author = {Heid, Esther and Probst, Daniel and Green, William H. and Madsen, Georg K. H.},
  journal = {Chemical Science},
  volume = {14},
  pages = {14229--14242},
  year = {2023},
  doi = {10.1039/D3SC02048G},
  url = {https://doi.org/10.1039/D3SC02048G}
}

@inproceedings{hua2024reactzyme,
  title = {{ReactZyme}: A Benchmark for Enzyme-Reaction Prediction},
  author = {Hua, Chenqing and Zhong, Bozitao and Luan, Sitao and Hong, Liang and Wolf, Guy and Precup, Doina and Zheng, Shuangjia},
  booktitle = {Advances in Neural Information Processing Systems},
  volume = {37},
  pages = {26415--26442},
  year = {2024},
  doi = {10.52202/079017-0832},
  url = {https://proceedings.neurips.cc/paper_files/paper/2024/hash/2e68b2367d2e0bc8dd6f0ff86e07c2eb-Abstract-Datasets_and_Benchmarks_Track.html}
}

@inproceedings{mikhael2024clipzyme,
  title = {{CLIPZ}yme: Reaction-Conditioned Virtual Screening of Enzymes},
  author = {Mikhael, Peter and Chinn, Itamar and Barzilay, Regina},
  booktitle = {Proceedings of the 41st International Conference on Machine Learning},
  pages = {35647--35663},
  year = {2024},
  editor = {Salakhutdinov, Ruslan and Kolter, Zico and Heller, Katherine and Weller, Adrian and Oliver, Nuria and Scarlett, Jonathan and Berkenkamp, Felix},
  volume = {235},
  series = {Proceedings of Machine Learning Research},
  publisher = {PMLR},
  url = {https://proceedings.mlr.press/v235/mikhael24a.html}
}

@article{schwaller2019moleculartransformer,
  title = {Molecular Transformer: A Model for Uncertainty-Calibrated Chemical Reaction Prediction},
  author = {Schwaller, Philippe and Laino, Teodoro and Gaudin, Theophile and Bolgar, Peter and Hunter, Christopher A. and Bekas, Costas and Lee, Alpha A.},
  journal = {ACS Central Science},
  volume = {5},
  number = {9},
  pages = {1572--1583},
  year = {2019},
  doi = {10.1021/acscentsci.9b00576},
  url = {https://doi.org/10.1021/acscentsci.9b00576}
}

@article{lee2019moleculartransformer,
  title = {Molecular Transformer Unifies Reaction Prediction and Retrosynthesis across Pharma Chemical Space},
  author = {Lee, Alpha A. and Yang, Qingyi and Sresht, Vishnu and Bolgar, Peter and Hou, Xinjun and Klug-McLeod, Jacquelyn L. and Butler, Christopher R.},
  journal = {Chemical Communications},
  volume = {55},
  pages = {12152--12155},
  year = {2019},
  doi = {10.1039/C9CC05122H},
  url = {https://doi.org/10.1039/C9CC05122H}
}

@article{morehead2025flowdock,
  title = {{FlowDock}: Geometric Flow Matching for Generative Protein-Ligand Docking and Affinity Prediction},
  author = {Morehead, Alex and Cheng, Jianlin},
  journal = {Bioinformatics},
  volume = {41},
  number = {Supplement\_1},
  pages = {i198--i206},
  year = {2025},
  doi = {10.1093/bioinformatics/btaf187},
  url = {https://doi.org/10.1093/bioinformatics/btaf187}
}

@article{peters2004growingstring,
  title = {A Growing String Method for Determining Transition States: Comparison to the Nudged Elastic Band and String Methods},
  author = {Peters, Baron and Heyden, Andreas and Bell, Alexis T. and Chakraborty, Arup K.},
  journal = {The Journal of Chemical Physics},
  volume = {120},
  number = {17},
  pages = {7877--7886},
  year = {2004},
  doi = {10.1063/1.1691018},
  url = {https://doi.org/10.1063/1.1691018}
}

@article{zimmerman2013reliable,
  title = {Reliable Transition State Searches Integrated with the Growing String Method},
  author = {Zimmerman, Paul M.},
  journal = {Journal of Chemical Theory and Computation},
  volume = {9},
  number = {7},
  pages = {3043--3050},
  year = {2013},
  doi = {10.1021/ct400319w},
  url = {https://doi.org/10.1021/ct400319w}
}

@article{bannwarth2019gfn2xtb,
  title = {{GFN2-xTB}--An Accurate and Broadly Parametrized Self-Consistent Tight-Binding Quantum Chemical Method with Multipole Electrostatics and Density-Dependent Dispersion Contributions},
  author = {Bannwarth, Christoph and Ehlert, Sebastian and Grimme, Stefan},
  journal = {Journal of Chemical Theory and Computation},
  volume = {15},
  number = {3},
  pages = {1652--1671},
  year = {2019},
  doi = {10.1021/acs.jctc.8b01176},
  url = {https://doi.org/10.1021/acs.jctc.8b01176}
}

@article{upadhyay2023enzrank,
  title = {Rank-Ordering of Known Enzymes as Starting Points for Re-Engineering Novel Substrate Activity Using a Convolutional Neural Network},
  author = {Upadhyay, Vikas and Boorla, Veda Sheersh and Maranas, Costas D.},
  journal = {Metabolic Engineering},
  volume = {78},
  pages = {171--182},
  year = {2023},
  doi = {10.1016/j.ymben.2023.06.001},
  url = {https://doi.org/10.1016/j.ymben.2023.06.001}
}

@article{du2025fusionesp,
  title = {{FusionESP}: Improved Enzyme--Substrate Pair Prediction by Fusing Protein and Chemical Knowledge},
  author = {Du, Zhenjiao and Fu, Weimin and Guo, Xiaolong and Caragea, Doina and Li, Yonghui},
  journal = {Journal of Chemical Information and Modeling},
  volume = {65},
  number = {6},
  pages = {2806--2817},
  year = {2025},
  doi = {10.1021/acs.jcim.4c02357},
  url = {https://doi.org/10.1021/acs.jcim.4c02357}
}

@article{kroll2023esp,
  title = {A General Model to Predict Small Molecule Substrates of Enzymes Based on Machine and Deep Learning},
  author = {Kroll, Alexander and Ranjan, Sahasra and Engqvist, Martin K. M. and Lercher, Martin J.},
  journal = {Nature Communications},
  volume = {14},
  number = {1},
  pages = {2787},
  year = {2023},
  doi = {10.1038/s41467-023-38347-2},
  url = {https://doi.org/10.1038/s41467-023-38347-2}
}

@article{kroll2024prosmith,
  title = {A Multimodal Transformer Network for Protein-Small Molecule Interactions Enhances Predictions of Kinase Inhibition and Enzyme--Substrate Relationships},
  author = {Kroll, Alexander and Ranjan, Sahasra and Lercher, Martin J.},
  journal = {PLOS Computational Biology},
  volume = {20},
  number = {5},
  pages = {e1012100},
  year = {2024},
  doi = {10.1371/journal.pcbi.1012100},
  url = {https://doi.org/10.1371/journal.pcbi.1012100}
}

@article{schreiner2022transition1x,
  title = {{Transition1x}: A Dataset for Building Generalizable Reactive Machine Learning Potentials},
  author = {Schreiner, Mathias and Bhowmik, Arghya and Vegge, Tejs and Busk, Jonas and Winther, Ole},
  journal = {Scientific Data},
  volume = {9},
  number = {1},
  pages = {779},
  year = {2022},
  doi = {10.1038/s41597-022-01870-w},
  url = {https://doi.org/10.1038/s41597-022-01870-w}
}

@article{duan2023oareactdiff,
  title = {Accurate Transition State Generation with an Object-Aware Equivariant Elementary Reaction Diffusion Model},
  author = {Duan, Chenru and Du, Yuanqi and Jia, Haojun and Kulik, Heather J.},
  journal = {Nature Computational Science},
  volume = {3},
  pages = {1045--1055},
  year = {2023},
  doi = {10.1038/s43588-023-00563-7},
  url = {https://doi.org/10.1038/s43588-023-00563-7}
}

@article{choi2023tsprediction,
  title = {Prediction of Transition State Structures of Gas-Phase Chemical Reactions via Machine Learning},
  author = {Choi, Sunghwan},
  journal = {Nature Communications},
  volume = {14},
  pages = {1168},
  year = {2023},
  doi = {10.1038/s41467-023-36823-3},
  url = {https://doi.org/10.1038/s41467-023-36823-3}
}

@article{duan2025reactot,
  title = {Optimal Transport for Generating Transition States in Chemical Reactions},
  author = {Duan, Chenru and Liu, Guan-Horng and Du, Yuanqi and Chen, Tianrong and Zhao, Qiyuan and Jia, Haojun and Gomes, Carla P. and Theodorou, Evangelos A. and Kulik, Heather J.},
  journal = {Nature Machine Intelligence},
  volume = {7},
  number = {4},
  pages = {615--626},
  year = {2025},
  doi = {10.1038/s42256-025-01010-0},
  url = {https://doi.org/10.1038/s42256-025-01010-0}
}

@article{galustian2025goflow,
  title = {{GoFlow}: Efficient Transition State Geometry Prediction with Flow Matching and {E(3)}-Equivariant Neural Networks},
  author = {Galustian, Leonard and Mark, Konstantin and Karwounopoulos, Johannes and Kovar, Maximilian P.-P. and Heid, Esther},
  journal = {Digital Discovery},
  volume = {4},
  number = {12},
  pages = {3492--3501},
  year = {2025},
  doi = {10.1039/D5DD00283D},
  url = {https://doi.org/10.1039/D5DD00283D}
}

@article{kim2024tsdiff,
  title = {Diffusion-Based Generative {AI} for Exploring Transition States from {2D} Molecular Graphs},
  author = {Kim, Seonghwan and Woo, Jeheon and Kim, Woo Youn},
  journal = {Nature Communications},
  volume = {15},
  number = {1},
  pages = {341},
  year = {2024},
  doi = {10.1038/s41467-023-44629-6},
  url = {https://doi.org/10.1038/s41467-023-44629-6}
}

@article{zhao2026spherediffts,
  title = {{SphereDiff-TS}: Sphere Space Diffusion Modeling for Accurate {3D} Transition State Geometry Prediction},
  author = {Zhao, Chong and Li, Pan and Zhang, Shu and Li, Chuanhao and Li, Zhaopeng and Tang, Yixin and Linghu, Keyan and Tang, Lei and Yang, Yuanyong},
  journal = {ACS Omega},
  volume = {11},
  number = {17},
  pages = {26048--26059},
  year = {2026},
  doi = {10.1021/acsomega.6c03301},
  url = {https://doi.org/10.1021/acsomega.6c03301}
}

@article{luo2026tsdfm,
  title = {Generative Flow Model on Distance Geometry for Predicting Transition States of Chemical Reactions},
  author = {Luo, Yufei and Gu, Xiang and Sun, Jian},
  journal = {Nature Communications},
  year = {2026},
  doi = {10.1038/s41467-026-74101-0},
  url = {https://doi.org/10.1038/s41467-026-74101-0}
}

@article{tuo2026molgen,
  title = {Flow Matching for Reaction Pathway Generation},
  author = {Tuo, Ping and Chen, Jiale and Li, Ju},
  journal = {Nature Communications},
  year = {2026},
  doi = {10.1038/s41467-026-75654-w},
  url = {https://doi.org/10.1038/s41467-026-75654-w}
}

@article{cui2025ezspecificity,
  title = {Enzyme Specificity Prediction Using Cross-Attention Graph Neural Networks},
  author = {Cui, Haiyang and Su, Yufeng and Dean, Tanner J. and Yu, Tianhao and Zhang, Zhengyi and Peng, Jian and Shukla, Diwakar and Zhao, Huimin},
  journal = {Nature},
  volume = {647},
  number = {8090},
  pages = {639--647},
  year = {2025},
  doi = {10.1038/s41586-025-09697-2},
  url = {https://doi.org/10.1038/s41586-025-09697-2}
}

@article{irwin2022chemformer,
  title = {{Chemformer}: A Pre-Trained Transformer for Computational Chemistry},
  author = {Irwin, Ross and Dimitriadis, Spyridon and He, Jiazhen and Bjerrum, Esben Jannik},
  journal = {Machine Learning: Science and Technology},
  volume = {3},
  number = {1},
  pages = {015022},
  year = {2022},
  doi = {10.1088/2632-2153/ac3ffb},
  url = {https://doi.org/10.1088/2632-2153/ac3ffb}
}

@article{tu2022graph2smiles,
  title = {Permutation Invariant Graph-to-Sequence Model for Template-Free Retrosynthesis and Reaction Prediction},
  author = {Tu, Zhengkai and Coley, Connor W.},
  journal = {Journal of Chemical Information and Modeling},
  volume = {62},
  number = {15},
  pages = {3503--3513},
  year = {2022},
  doi = {10.1021/acs.jcim.2c00321},
  url = {https://doi.org/10.1021/acs.jcim.2c00321}
}

@article{sagawa2025reactiont5,
  title = {{ReactionT5}: A Pre-Trained Transformer Model for Accurate Chemical Reaction Prediction with Limited Data},
  author = {Sagawa, Tatsuya and Kojima, Ryosuke},
  journal = {Journal of Cheminformatics},
  volume = {17},
  pages = {126},
  year = {2025},
  doi = {10.1186/s13321-025-01075-4},
  url = {https://doi.org/10.1186/s13321-025-01075-4}
}

@inproceedings{bi2021nerf,
  title = {Non-Autoregressive Electron Redistribution Modeling for Reaction Prediction},
  author = {Bi, Hangrui and Wang, Hengyi and Shi, Chence and Coley, Connor and Tang, Jian and Guo, Hongyu},
  booktitle = {Proceedings of the 38th International Conference on Machine Learning},
  series = {Proceedings of Machine Learning Research},
  volume = {139},
  pages = {904--913},
  year = {2021},
  publisher = {PMLR},
  url = {https://proceedings.mlr.press/v139/bi21a.html}
}

@inproceedings{meng2023reactionsink,
  title = {Doubly Stochastic Graph-Based Non-Autoregressive Reaction Prediction},
  author = {Meng, Ziqiao and Zhao, Peilin and Yu, Yang and King, Irwin},
  booktitle = {Proceedings of the Thirty-Second International Joint Conference on Artificial Intelligence},
  pages = {4064--4072},
  year = {2023},
  doi = {10.24963/ijcai.2023/452},
  url = {https://doi.org/10.24963/ijcai.2023/452}
}

@article{sacha2021megan,
  title = {Molecule Edit Graph Attention Network: Modeling Chemical Reactions as Sequences of Graph Edits},
  author = {Sacha, Miko{\l}aj and B{\l}a{\.z}, Miko{\l}aj and Byrski, Piotr and D{\k a}browski-Tuma{\'n}ski, Pawe{\l} and Chromi{\'n}ski, Miko{\l}aj and Loska, Rafa{\l} and W{\l}odarczyk-Pruszy{\'n}ski, Pawe{\l} and Jastrz{\k e}bski, Stanis{\l}aw},
  journal = {Journal of Chemical Information and Modeling},
  volume = {61},
  number = {7},
  pages = {3273--3284},
  year = {2021},
  doi = {10.1021/acs.jcim.1c00537},
  url = {https://doi.org/10.1021/acs.jcim.1c00537}
}

@article{truchon2007bedroc,
  title = {Evaluating Virtual Screening Methods: Good and Bad Metrics for the ``Early Recognition'' Problem},
  author = {Truchon, Jean-Fran{\c{c}}ois and Bayly, Christopher I.},
  journal = {Journal of Chemical Information and Modeling},
  volume = {47},
  number = {2},
  pages = {488--508},
  year = {2007},
  doi = {10.1021/ci600426e},
  url = {https://doi.org/10.1021/ci600426e}
}

@inproceedings{salimans2022progressive,
  title = {Progressive Distillation for Fast Sampling of Diffusion Models},
  author = {Salimans, Tim and Ho, Jonathan},
  booktitle = {International Conference on Learning Representations},
  year = {2022},
  url = {https://arxiv.org/abs/2202.00512}
}

@inproceedings{song2021ddim,
  title = {Denoising Diffusion Implicit Models},
  author = {Song, Jiaming and Meng, Chenlin and Ermon, Stefano},
  booktitle = {International Conference on Learning Representations},
  year = {2021},
  url = {https://arxiv.org/abs/2010.02502}
}

@article{warshel2006electrostatic,
  title = {Electrostatic Basis for Enzyme Catalysis},
  author = {Warshel, Arieh and Sharma, Pankaz K. and Kato, Mitsunori and Xiang, Yun and Liu, Hanbin and Olsson, Mats H. M.},
  journal = {Chemical Reviews},
  volume = {106},
  number = {8},
  pages = {3210--3235},
  year = {2006},
  doi = {10.1021/cr0503106},
  url = {https://doi.org/10.1021/cr0503106}
}

@article{schramm2011enzymatic,
  title = {Enzymatic Transition States, Transition-State Analogs, Dynamics, Thermodynamics, and Lifetimes},
  author = {Schramm, Vern L.},
  journal = {Annual Review of Biochemistry},
  volume = {80},
  pages = {703--732},
  year = {2011},
  doi = {10.1146/annurev-biochem-061809-100742},
  url = {https://doi.org/10.1146/annurev-biochem-061809-100742}
}

@article{fried2014electricfields,
  title = {Extreme Electric Fields Power Catalysis in the Active Site of Ketosteroid Isomerase},
  author = {Fried, Stephen D. and Bagchi, Sayan and Boxer, Steven G.},
  journal = {Science},
  volume = {346},
  number = {6216},
  pages = {1510--1514},
  year = {2014},
  doi = {10.1126/science.1259802},
  url = {https://doi.org/10.1126/science.1259802}
}

@article{blomberg2013precision,
  title = {Precision Is Essential for Efficient Catalysis in an Evolved Kemp Eliminase},
  author = {Blomberg, Rebecca and Kries, Hajo and Pinkas, Daniel M. and Mittl, Peer R. E. and Gr{\"u}tter, Markus G. and Privett, Heidi K. and Mayo, Stephen L. and Hilvert, Donald},
  journal = {Nature},
  volume = {503},
  pages = {418--421},
  year = {2013},
  doi = {10.1038/nature12623},
  url = {https://doi.org/10.1038/nature12623}
}

@article{ohashi2020alderene,
  title = {An Enzymatic Alder--Ene Reaction},
  author = {Ohashi, Masao and Jamieson, Cooper S. and Cai, Yujuan and Tan, Dan and Kanayama, Daiki and Tang, Man-Cheng and Anthony, Sarah M. and Chari, Jason V. and Barber, Joyann S. and Picazo, Elias and Kakule, Thomas B. and Cao, Shugeng and Garg, Neil K. and Zhou, Jiahai and Houk, K. N. and Tang, Yi},
  journal = {Nature},
  volume = {586},
  number = {7827},
  pages = {64--69},
  year = {2020},
  doi = {10.1038/s41586-020-2743-5},
  url = {https://doi.org/10.1038/s41586-020-2743-5}
}

@article{wang2026metareact,
  title = {{MetaReact}: A Reaction-Aware Transformer for End-to-End Prediction of Drug Metabolism},
  author = {Wang, Yitian and Rao, Jingxin and Zhang, Wei and Shi, Yuqi and Zeng, Chuanlong and Cui, Rongrong and Wang, Yinquan and Xiong, Jiacheng and Li, Xutong and Zheng, Mingyue},
  journal = {bioRxiv},
  year = {2026},
  doi = {10.64898/2026.03.14.711529},
  url = {https://doi.org/10.64898/2026.03.14.711529}
}

@article{tian2021cyproduct,
  title = {{CyProduct}: A Software Tool for Accurately Predicting the Byproducts of Human Cytochrome {P450} Metabolism},
  author = {Tian, Siyang and Cao, Xuan and Greiner, Russell and Li, Carin and Guo, Anchi and Wishart, David S.},
  journal = {Journal of Chemical Information and Modeling},
  volume = {61},
  number = {6},
  pages = {3128--3140},
  year = {2021},
  doi = {10.1021/acs.jcim.1c00144},
  url = {https://doi.org/10.1021/acs.jcim.1c00144}
}

@misc{kim2025cypmap,
  title = {{CYP-MAP}: A Multi-Level {GNN} Model for Site of Metabolism and Metabolite Prediction},
  author = {Kim, Jisan and Han, Ri and Lee, Yoonji},
  year = {2025},
  howpublished = {\url{https://github.com/qwon135/CYP-MAP}},
  note = {Software repository}
}

@article{fehlau2020modular,
  title = {Modular Enzymatic Cascade Synthesis of Nucleotides Using a {(d)ATP} Regeneration System},
  author = {Fehlau, Maryke and Kaspar, Felix and Hellendahl, Katja F. and Schollmeyer, Julia and Neubauer, Peter and Wagner, Anke},
  journal = {Frontiers in Bioengineering and Biotechnology},
  volume = {8},
  pages = {854},
  year = {2020},
  doi = {10.3389/fbioe.2020.00854}
}

@article{cossin2025engineering,
  title = {Engineering the Specificity of {Acetyl-CoA} Synthetase for Diverse {Acyl-CoA} Thioester Generation},
  author = {Cossin, Jared R. and Paulsel, Thaddeus Q. and Castelli, Kim and Wcisel, Breck and Malico, Alexandra A. and Williams, Gavin J.},
  journal = {ACS Chemical Biology},
  volume = {20},
  number = {4},
  pages = {930--941},
  year = {2025},
  doi = {10.1021/acschembio.5c00014}
}

@article{grambow2020reactants,
  title = {Reactants, products, and transition states of elementary chemical reactions based on quantum chemistry},
  author = {Grambow, Colin A. and Pattanaik, Lagnajit and Green, William H.},
  journal = {Scientific Data},
  volume = {7},
  pages = {137},
  year = {2020},
  doi = {10.1038/s41597-020-0460-4}
}
\bibliographystyle{iclr2027_conference}

\appendix
\begingroup
\setlength{\textfloatsep}{10pt plus 2pt minus 2pt}
\setlength{\floatsep}{8pt plus 2pt minus 2pt}
\setlength{\intextsep}{8pt plus 2pt minus 2pt}
\raggedbottom
\allowdisplaybreaks[1]
\section{Additional Methodological and Experimental Details}
\label{app:additional-details}

This appendix describes the enzyme-swap diagnostic, offline construction of
transition-state supervision, generator training and sampling, downstream
interfaces, and evaluation protocols. Section~\ref{app:task-transfer} separates downstream implementation from
the supplementary ablation results. Notation follows the main text.

\subsection{Enzyme-Swap Diagnostics}
\label{app:enzyme-intervention}

\noindent\textbf{Data and Candidates.}
We rebuild labels from the 102 substrates in the released CYP-MAP test set~\citep{kim2025cypmap},
obtaining 222 canonical reactant-product groups over 90 target-bearing
reactants. RDKit canonicalization retains stereochemistry, formal charge,
isotopes, and all product components. Each group uses the same nine candidates:
CYP1A2, CYP2A6, CYP2B6, CYP2C8, CYP2C9, CYP2C19, CYP2D6, CYP2E1, and CYP3A4.
All recorded isoforms for that group are positives; the others are unannotated
alternatives. Candidate construction uses only these labels and retains every
group, giving 1,998 conditions and 2,922 positive-alternative pairs per model.
We additionally evaluate \method on the same diagnostic dataset, which is
excluded from its training data, and report its results in the tables below.

\noindent\textbf{Frozen Target Scoring.}
MetaReact~\citep{wang2026metareact} and EC3-MT use length-normalized,
teacher-forced target log-likelihood, with strict ReactSeq round-trip validation
for MetaReact. CYP-MAP~\citep{kim2025cypmap} uses its official five-checkpoint
ensemble, and CyProduct~\citep{tian2021cyproduct} uses the unmodified official
program; both retain a native score only for an exact complete-target match.
EC3-MT uses the fixed step-7,000 checkpoint for Table~\ref{tab:product-main}.
All parameters remain frozen, and scores are compared only within each model.

\noindent\textbf{Ranking and Uncertainty.}
Available target scores rank above missing scores, which form one bottom tie
block. Top-1 is the positive fraction of the highest tie
block; MRR averages the reciprocal rank of the first positive under uniform
ordering within ties. All 222 groups are retained. The random-guess Top-1 reference
is 26.58\%, averaged from each group's positive count divided by nine.
Figure~\ref{fig:fixed-target-ranking} uses 95\%
percentile intervals from 1,000 bootstrap samples clustered by canonical
reactant. Table~\ref{tab:fixed-target-coverage} separates score availability from
score-only comparisons, for which both candidates must have numeric scores.
Score-only preference is the annotated enzyme's win rate, with half credit
for ties. The tie rate is the fraction of all 2,922 positive-alternative pairs
with equal stored numeric scores or with both scores missing. Equality uses
the stored values without a tuned tolerance. Coverage uses the 1,998
candidate conditions as its denominator. Bootstrap resampling retains all groups and
pairs from each sampled reactant; pairwise statistics retain pair weighting
and Top-1 and MRR retain group weighting.

\begin{table}[!htbp]
\centering
\footnotesize
\caption{Additional fixed-target results. Coverage is target-score availability.
Top-1 and score-only preference include 95\% CIs; score-only comparisons
use the listed eligible pairs (2,922 total).}
\label{tab:fixed-target-coverage}
\setlength{\tabcolsep}{1.5pt}
\begin{tabular*}{\columnwidth}{@{\extracolsep{\fill}}lrrrrrr@{}}
\toprule
Model & Coverage (\%) & Top-1 (\%) & MRR & Ties (\%) & Score-only (\%) & Pairs \\
\midrule
MetaReact & 28.83 & 37.99 [32.98, 43.82] & 0.571 & 74.54 & 74.19 [64.24, 82.94] & 744 \\
CYP-MAP & 12.31 & 39.44 [33.49, 45.56] & 0.569 & 78.03 & 77.57 [68.95, 85.53] & 272 \\
CyProduct & 22.57 & 44.84 [38.48, 51.41] & 0.614 & 55.41 & 64.00 [54.38, 73.36] & 418 \\
EC3-MT & 100.00 & 24.21 [19.49, 30.35] & 0.465 & 81.72 & 51.68 [50.14, 53.21] & 2,922 \\
\textbf{\method} & 100.00 & 78.19 [72.81, 84.57] & 0.860 & 1.47 & 86.34 [81.12, 91.63] & 2,922 \\
\bottomrule
\end{tabular*}
\end{table}

\noindent\textbf{Generated-Product Invariance.}
Generation uses only the reactant and enzyme. MetaReact aggregates its official
ten enumerations and ten beams by inverse-squared-rank votes, retaining complete
products and strict source/product ReactSeq round-trip checks. CYP-MAP uses
native rank 1; CyProduct uses the maximum native score. EC3-MT uses beam size 5,
maximum length 224, and no length penalty, retaining its first beam.
Unchanged product is the fraction of all 2,922 swaps yielding identical valid
top-ranked complete-product sets. Native top-rank ties are compared as sets;
missing or failed outputs contribute zero. Table~\ref{tab:product-invariance}
separates this rate from invariance conditional on two valid outputs.
Its intervals use 1,000 bootstrap replicates clustered by canonical reactant.

\begin{table}[!htbp]
\centering
\footnotesize
\caption{Product invariance after enzyme replacement. Each model uses 2,922
swaps. Conditional rates use only the listed valid pairs (95\% CIs).}
\label{tab:product-invariance}
\setlength{\tabcolsep}{4pt}
\begin{tabular*}{\columnwidth}{@{\extracolsep{\fill}}lrrr@{}}
\toprule
Model & Valid pairs & Unchanged (\%) & Conditional (\%) \\
\midrule
MetaReact & 712 & 23.34 & 95.79 [88.92, 100.00] \\
CYP-MAP & 1,004 & 31.72 & 92.33 [86.16, 97.36] \\
CyProduct & 1,077 & 23.03 & 62.49 [53.03, 71.64] \\
EC3-MT & 2,256 & 69.37 & 89.85 [86.89, 92.63] \\
\textbf{\method} & 2,801 & 11.35 & 11.84 [8.83, 17.58] \\
\bottomrule
\end{tabular*}
\end{table}

\FloatBarrier
\subsection{Transition-State Target Construction}
\label{app:ts-construction}

We use ``TS estimate'' to denote the substrate geometry associated with the
highest-energy internal image of the enzyme-conditioned GSM path, which
serves as the model's prediction target. This path-derived target is our
\emph{operational transition-state reference}. The ordered path supplies
the return and advance correction targets in Section~\ref{subsec:ts-modeling}.

\noindent\textbf{Offline Endpoint Preparation.}
For each eligible reaction, we dock the reactant and product endpoints
separately into the enzyme pocket with FlowDock
\citep{morehead2025flowdock}. We use the released
\path{esmfold_prior_paper_weights-EMA} checkpoint, 20 inference steps,
one sample per endpoint, and the rank-1 pose. The endpoints are repaired when
needed, placed in a common atom order, optimized under the same constraints
for at most 150 steps, and connected by a double-ended
molecularGSM path \citep{peters2004growingstring,zimmerman2013reliable} using
GFN2-xTB energies and gradients \citep{bannwarth2019gfn2xtb}. Each path uses
nine nodes, 80 maximum optimization iterations, 30 step-optimization
iterations, mobile-coordinate RMS gradient tolerance
\(5\times10^{-4}\,E_h/\mathrm{bohr}\), node-addition tolerance
0.1, SSM displacement limit 0.8, and minimum spacing 5.0. The molecularGSM
product limit is 100 and its final-TS type is 1. The total charge and number
of unpaired electrons are assigned to the complete substrate--pocket cluster.
We remove failed path searches, atom-correspondence errors, and structurally
invalid outputs.

\noindent\textbf{Energy-Evaluation System.}
The pocket includes annotated active-site residues and residues within
5.0~\AA{} of substrate heavy atoms in either docked endpoint, retaining
essential catalytic waters, cofactors, and first-shell metal ligands.
The endpoint selections are united in a common protein frame, with one atom
set and mapping throughout the path. Preparation uses reference pH~7.0;
His protonation follows local hydrogen bonds, with catalytic and metal-binding
residues assigned individually. Peripheral truncations are hydrogen-capped
along the original bonds (C--H: 1.09~\AA), retaining functional backbone
segments. Boundary C$\alpha$ and peripheral backbone heavy atoms are fixed;
substrates, catalytic side chains, relevant hydrogens, and catalytic waters
remain mobile. Charge is determined from the complete prepared cluster;
closed-shell systems use zero unpaired electrons, with metal and radical
states specified individually. GFN2-xTB evaluates the entire cluster,
including fixed atoms. Pocket coordinates are implicit in
\(E_{\mathrm{xTB}}(\mathbf X)\); exported targets retain only mapped
reacting-molecule atoms. Prepared clusters, fixed-atom masks, protonation,
capping, and charge/spin assignments are retained.

\noindent\textbf{Transition-State Target.}
For reaction \(i\), molecularGSM produces the ordered path
\(\Gamma_i=(\mathbf X_i^{(0)},\ldots,\mathbf X_i^{(K)})\) defined in
Eq.~\eqref{eq:reaction-frame-sequence}. For total cluster charge \(q_i^{\mathrm{chg}}\)
and unpaired-electron count \(n_i^{\mathrm{unp}}\), GFN2-xTB evaluates each
frame as
\(E_{i,k}=E_{\mathrm{xTB}}
(\mathbf X_i^{(k)};q_i^{\mathrm{chg}},n_i^{\mathrm{unp}})\) and supplies the
gradient used by Eq.~\eqref{eq:path-derived-ts-target}. After convergence, we
select the highest-energy internal frame:
\begin{equation}
\begin{aligned}
    k_i^\star
    &=
    \arg\max_{1\leq k\leq K-1} E_{i,k},\\
    \mathbf X_i^{TS}
    &=
    \mathbf X_i^{(k_i^\star)},\qquad
    D_{i,ab}^{TS}
    &=
    \left\|
    \mathbf x_{i,a}^{(k_i^\star)}-\mathbf x_{i,b}^{(k_i^\star)}
    \right\|_2 .
\end{aligned}
\label{eq:app-path-target}
\end{equation}
The substrate geometry of this semiempirical path maximum defines the
operational transition-state reference used for supervision and evaluation. Endpoint docking, path frames, energies, and gradients belong to the
offline supervision pipeline. The learned model encodes the enzyme and
reactants separately; neither training nor inference takes their docked
complex as an input.

\subsection{Transition-State Generator Details}
\label{app:model-formulation}

This subsection expands the three learned components in
Section~\ref{subsec:ts-modeling}: interaction memory, residual denoising, and
reaction path correction. It concludes with their joint objective.

In Figure~\ref{fig:method-overview}, the Denoiser is the Atom--Pair
Transformer \(f_\phi\), and Sampling Update denotes the deterministic DDIM
step. The molecular views schematically illustrate distances reconstructed
as \(\mathbf D^R+s_\Delta\mathbf R_t\); \(\mathbf R_t\) itself is a
distance residual, rather than an atomic coordinate configuration.

\noindent\textbf{Input Geometry and Cross-System Features.}
Let \(D_{RE}\in\mathbb R^{n\times l}\) denote the atom-residue distance
channel. We set \(D_{RE}=0\) throughout training and inference, so the
interaction encoder does not require an enzyme-reactant docking pose. This
channel is distinct from the within-reactant distance matrix
\(D^R_{ab}=\|x_a-x_b\|_2\). Enzyme conditioning enters through residue
features and learned cross-pair interactions.

\noindent\textbf{Pairwise Interaction Encoding.}
The reactant pair state includes the within-reactant geometry:
\begin{equation}
    B_{RR}
    \leftarrow
    \operatorname{Sym}\!\left(
    B_{RR}+
    \operatorname{MLP}_D\!\left(
    \operatorname{RBF}\!\left(\operatorname{clip}(D^R,0,40\,\text{\AA})\right)
    \right)
    \right),
\label{eq:app-reactant-distance-pair}
\end{equation}
where \(\operatorname{RBF}\) is a fixed 32-center Gaussian basis spanning
\([0,40]\,\text{\AA}\), \(\operatorname{MLP}_D\) is a learned
Linear-GELU-Linear projection, and
\(\operatorname{Sym}\) symmetrizes the pair state.
The atom and residue state vectors \(h_a^R\) and \(h_r^E\) are projected
to the pair width and added to form
\(C_{ar}=W_Rh_a^R+W_Eh_r^E\), where \(W_R\) and \(W_E\) are learned
linear maps into the common cross-pair feature space. The first axial attention
operates over atoms while holding residue \(r\) fixed. For head \(h\), its
attention logit is
\begin{equation}
    \xi_{ab\mid r}^{h}
    =
    \frac{(q_{ar}^{h})^{\top}k_{br}^{h}}{\sqrt{d_h}}
    +
    \operatorname{clip}\!\left(
    (w_{RR}^{h})^{\top}B_{RR,ab},
    -b_{\max},b_{\max}
    \right).
\label{eq:app-cross-pair-atom-axis}
\end{equation}
The queries, keys, and values are learned projections of normalized
cross-pair states. The second axial attention operates over enzyme residues
while holding atom \(a\) fixed:
\begin{equation}
    \xi_{rs\mid a}^{h}
    =
    \frac{(\widetilde q_{ar}^{h})^{\top}
    \widetilde k_{as}^{h}}{\sqrt{d_h}}
    +
    \operatorname{clip}\!\left(
    (w_{EE}^{h})^{\top}B_{EE,rs},
    -b_{\max},b_{\max}
    \right).
\label{eq:app-cross-pair-residue-axis}
\end{equation}
We set \(b_{\max}=8\). Each attention output is combined through a
\(\tanh\)-gated residual update and layer normalization. The two axial
updates produce the cross-pair state \(B_{RE}\) in the shared interaction
memory \(\mathcal M(\enzyme,\reactants)\) described in
Section~\ref{subsec:ts-modeling}.
Padding masks exclude invalid atoms and residues, and
\(B_{ER}=B_{RE}^{\top}\). Thus, each cross-pair state depends
on its atom and residue content, while \(B_{RR}\) and
\(B_{EE}\) organize information along the two axes. Setting \(D_{RE}=0\)
does not set \(B_{RE}\) to zero: the latter is the learned cross-pair state
produced by these axial attention operations.

\noindent\textbf{Reactant-Relative Residual Diffusion.}
Following Eq.~\eqref{eq:ts-forward-diffusion}, the clean target is
\(\mathbf R_0=(\mathbf D^{TS}-\mathbf D^R)/s_\Delta\), and
\(\mathbf R_t\) is its noisy diffusion state. The denoiser \(f_\phi\)
initializes
\begin{equation}
\begin{aligned}
    H_{R,t}^{(0)}
    &=H_R,\\
    B_t^{(0)}
    &=
    \operatorname{PairMask}\!\left(
    \operatorname{Emb}_{R}(\mathbf R_t)
    +W_BB_{RR}
    +\operatorname{Emb}_{\mathrm{sc}}
    (\mathbf R_{\mathrm{sc}})
    \right),
\end{aligned}
\label{eq:app-ts-state-init}
\end{equation}
where \(\operatorname{Emb}_{R}\) embeds the noisy scalar residual,
\(W_B\) projects the within-reactant pair state to the dynamic pair width,
\(\operatorname{Emb}_{\mathrm{sc}}\) embeds the optional clean-residual
self-condition \(\mathbf R_{\mathrm{sc}}\), and
\(\operatorname{PairMask}\) symmetrizes the pair state and removes invalid
atom pairs while retaining diagonal pair features. A missing
self-condition is represented by \(\mathbf R_{\mathrm{sc}}=0\). The timestep
embedding is \(e_t=\operatorname{MLP}_t(\operatorname{TimeEmb}(t))\).
For head \(h\) in denoising block \(\ell\), atom self-attention and
cross-attention from atoms to enzyme residues use
\begin{equation}
\begin{aligned}
    \xi_{ab}^{RR,\ell,h}
    &=
    \frac{(q_a^{\ell,h})^\top k_b^{\ell,h}}{\sqrt{d_h}}
    +(w_{RR}^{\ell,h})^\top
    (B_{RR,ab}+B_{t,ab}^{(\ell-1)}),\\
    \xi_{ar}^{RE,\ell,h}
    &=
    \frac{(\widetilde q_a^{\ell,h})^\top k_r^{E,\ell,h}}
    {\sqrt{d_h}}
    +(w_{RE}^{\ell,h})^\top B_{RE,ar} .
\end{aligned}
\label{eq:app-ts-attention}
\end{equation}
Here \(B_t^{(\ell-1)}\) is the dynamic reactant pair state entering block
\(\ell\), \(d_h\) is the attention-head width, and all Q/K/V and pair
projections are learned. The cross-pair state \(B_{RE,ar}\)
depends on both the atom and residue and therefore provides a pair-specific
attention bias. Candidate identity also enters through the residue keys and
values, so attention from atoms to enzyme residues combines residue content
with the structured cross-pair context.

We summarize the time-conditioned atom updates as
\begin{equation}
    \widetilde H_{R,t}^{(\ell)}
    =
    \operatorname{AtomBlock}_{\ell}
    \left(
    H_{R,t}^{(\ell-1)},H_E;
    B_{RR}+B_t^{(\ell-1)},B_{RE},e_t
    \right).
\label{eq:app-atom-update}
\end{equation}
Here, \(\operatorname{AtomBlock}_{\ell}\) applies pair-biased atom
self-attention, cross-attention from atoms to residues, and a feed-forward
update;
adaptive layer normalization uses \(e_t\) in all three operations. The
updated atom states refresh the reactant pair representation through a
projected multiplicative update:
\begin{equation}
    O_{ab}^{(\ell)}
    =
    W_{\mathrm{opm},O}\!\left[
    (W_{\mathrm{opm},L}\widetilde H_{R,t,a}^{(\ell)})
    \odot
    (W_{\mathrm{opm},R}\widetilde H_{R,t,b}^{(\ell)})
    \right].
\label{eq:app-pair-components}
\end{equation}
The cross-pair states provide a second pair update. We first average over
valid enzyme residues and then combine the resulting atom-wise contexts. Let
\(m_r^E\in\{0,1\}\) indicate whether residue \(r\) is valid:
\begin{equation}
\begin{aligned}
    \overline B_{RE,a}
    &=
    \frac{\sum_r m_r^E B_{RE,ar}}
    {\max(1,\sum_r m_r^E)},\\
    P_{ab}^{RE}
    &=
    \operatorname{MLP}_P\!\left(
    \operatorname{CONCAT}(\overline B_{RE,a},\overline B_{RE,b})
    \right).
\end{aligned}
\label{eq:app-pocket-pair-update}
\end{equation}
The pair-state update is
\begin{equation}
\begin{aligned}
    \widetilde B_{t,ab}^{(\ell)}
    &=
    B_{t,ab}^{(\ell-1)}
    +\tanh(\gamma_{\mathrm{mul}})O_{ab}^{(\ell)}
    +\tanh(\gamma_{\mathrm{cross}})P_{ab}^{RE},\\
    \overline B_t^{(\ell)}
    &=
    \operatorname{Sym}
    \big(\widetilde B_t^{(\ell)}\big),\\
    B_{t,\mathrm{tri}}^{(\ell)}
    &=
    \operatorname{Sym}\!\left(
    \operatorname{Tri}_{\ell}
    (\overline B_t^{(\ell)};\mathbf m_{RR})
    \right),\\
    H_{R,t}^{(\ell)}
    &=
    \widetilde H_{R,t}^{(\ell)}
    +\tanh(\gamma_{\mathrm{pair}})
    \operatorname{PairToAtom}
    \big(B_{t,\mathrm{tri}}^{(\ell)};\mathbf m_{RR}\big),\\
    B_t^{(\ell)}
    &=
    \mathbf m_{RR}\odot B_{t,\mathrm{tri}}^{(\ell)},
\end{aligned}
\label{eq:app-pair-update}
\end{equation}
where the three \(\gamma\)'s are learned scalar gates and
\(\operatorname{Tri}_{\ell}\) applies triangle multiplication, triangle
attention, and a pair transition while masking their residual updates.
\(\mathbf m_{RR}\) is the valid reactant-pair mask. Aggregation from pairs to
atoms uses the same mask before invalid pair entries are removed. After \(L=2\)
blocks, the base denoising outputs are
\begin{equation}
\begin{aligned}
    \widetilde{\mathbf R}_0^{(t)}
    &=
    \mathbf m_{RR}\odot
    \operatorname{SymZeroDiag}\!\left(
    \operatorname{Head}_{R}\!\left(B_t^{(L)}\right)
    \right),\\
    H_{R,t}^{\mathrm{out}}
    &=H_{R,t}^{(L)},\qquad
    B_{RR,t}^{\mathrm{out}}=B_t^{(L)}.
\end{aligned}
\label{eq:app-ts-base-readout}
\end{equation}
Here \(\operatorname{SymZeroDiag}\) symmetrizes the scalar residual,
sets its diagonal to zero, and the pair mask removes invalid atom pairs.
The same mask is used by the distance losses. Equation~\eqref{eq:ts-process-correction}
then applies the learned path correction to obtain
\(\widehat{\mathbf R}_0^{(t)}\).

\noindent\textbf{Reaction Path Correction.}
For each denoiser estimate \(\widetilde{\mathbf R}_0^{(t)}\), we interpolate
aligned adjacent reaction frames and select the nearest path position
\(\mathbf R_\Gamma^{(j)}\) by valid-pair distance error. Advancement follows
the cached structural arc toward the path maximum by at most
\(1\,\text{\AA}\), stopping at the maximum. The
return and advance targets in Eq.~\eqref{eq:ts-correction-targets} are
\[
    \mathbf C_r^\star(\widetilde{\mathbf R}_0^{(t)})
    =\mathbf R_\Gamma^{(j)}-\widetilde{\mathbf R}_0^{(t)},
    \qquad
    \mathbf C_a^\star(\widetilde{\mathbf R}_0^{(t)})
    =\mathbf R_\Gamma^{(j+1)}-\mathbf R_\Gamma^{(j)}.
\]
When \(j\) is the terminal transition-state position, we set
\(\mathbf R_\Gamma^{(j+1)}=\mathbf R_\Gamma^{(j)}=\mathbf R_0\), yielding zero
advance correction. Both targets vanish when the estimate reaches the path maximum
\(\mathbf R_0\). The nearest-path RMS is retained only as a diagnostic of
path assignment and is not itself a supervision target. Target construction is
detached from gradient computation.

We supervise the Corrector on the current denoiser estimate and on a path frame
perturbed by \(0.15\,\text{\AA}\) coordinate noise. Given the estimate,
diffusion time \(t\), and interaction memory \(\mathcal M\), the Corrector
\(g_\phi\) first predicts pre-bounded branches
\(\overline{\mathbf C}_\phi^r\) and \(\overline{\mathbf C}_\phi^a\). A shared factor controls their total
amplitude before returning the corrections \(\mathbf C_\phi^r\) and \(\mathbf C_\phi^a\) used
in Eq.~\eqref{eq:ts-process-correction}. With
\(\overline{\mathbf C}_\phi=\overline{\mathbf C}_\phi^r+\overline{\mathbf C}_\phi^a\),
\[
\begin{aligned}
    \kappa_\phi(t,\overline{\mathbf C}_\phi)
    &=0.25\tanh\!\left[
      \gamma+0.10\tanh\!\left(\operatorname{MLP}_s(e_t)\right)\right]
      \min\!\left(
      1,\frac{\rho}{
      \max\{\operatorname{RMS}_{\mathbf m_{RR}}(\overline{\mathbf C}_\phi),\varepsilon\}}
      \right),\\
    \mathbf C_\phi^r&=\kappa_\phi(t,\overline{\mathbf C}_\phi)\overline{\mathbf C}_\phi^r,\qquad
    \mathbf C_\phi^a=\kappa_\phi(t,\overline{\mathbf C}_\phi)\overline{\mathbf C}_\phi^a .
\end{aligned}
\]
The outputs of \(g_\phi\) in Eq.~\eqref{eq:ts-process-correction} are
the bounded fields \(\mathbf C_\phi^r\) and \(\mathbf C_\phi^a\); their
sum is added directly to \(\widetilde{\mathbf R}_0^{(t)}\).
Here \(\operatorname{RMS}_{\mathbf m_{RR}}\) is computed under the valid-pair
mask, \(\varepsilon\) is a numerical stabilizer, and \(e_t\) is the
diffusion-time embedding. The Corrector uses the same residual-target scale
\(s_\Delta\) as the denoiser and correction losses. The formal configuration
uses a bounded correction gate with maximum absolute value \(0.25\) and a
time-offset scale of \(0.10\). The RMS bound is
\(\rho=1\,\text{\AA}/s_\Delta\), applied to the summed raw correction
before gating; this bound is separate from the path-advancement step above.
The initialization
\(\gamma=\operatorname{atanh}(0.1)\) gives an initial gate scale near \(0.025\).

The return and advance losses in Eq.~\eqref{eq:ts-training-objective}
are implemented as \(\mathcal L_c\), evaluated on both the current and
perturbed estimates to supervise the two applied corrections:
\begin{equation}
    \mathcal L_c
    =
    \sum_{\chi\in\{\mathrm{live},\mathrm{pert}\}}\!\left[
    \operatorname{SmoothL1}_{0.1}(\mathbf C_{\phi,\chi}^r,\mathbf C_{r,\chi}^\star)
    +\operatorname{SmoothL1}_{0.1}(\mathbf C_{\phi,\chi}^a,\mathbf C_{a,\chi}^\star)
    \right].
\label{eq:app-correction-loss}
\end{equation}
Here \(\mathrm{live}\) denotes the current denoiser estimate and
\(\mathrm{pert}\) the perturbed path estimate.
\(\operatorname{SmoothL1}_{0.1}\) instantiates the robust regression loss
\(\ell\) in Eq.~\eqref{eq:ts-training-objective}; it is quadratic near zero
and linear beyond an absolute error of \(0.1\).

The auxiliary correction terms set both fields to zero at
\(\mathbf R_0\), align their direction and magnitude with the local path,
and regularize the corrected distance matrix. We denote these terms by
\(\mathcal L_{\mathrm{fix}}\), \(\mathcal L_{\mathrm{profile}}\), and
\(\mathcal L_{\mathrm{valid}}\), with
\(\mathcal L_{\mathrm{fix}}=
\operatorname{SmoothL1}_{0.1}(\mathbf C_\phi^r(\mathbf R_0),0)+
\operatorname{SmoothL1}_{0.1}(\mathbf C_\phi^a(\mathbf R_0),0)\).
The profile term covers path progress, distance and energy gap to the peak,
local energy slope, peak sharpness and confidence, and the direction and
magnitude of the advance correction.
Progress is the clipped frame offset from the peak; peak distance is normalized
by the corresponding half-path arc length. Energy gap and sharpness use the
internal-frame energy range, while confidence combines normalized peak separation
and slope consistency. Slope has three classes; advance targets encode
RMS amplitude and normalized direction. Scalar targets use SmoothL1 regression,
slope uses cross-entropy, and direction uses cosine loss.
The corresponding weights are \(0.05,0.05,0.025,0.025,0.01,0.01,0.025\), and
\(0.025\). The validity term penalizes gate deviation from \(0.025\) and
the normalized error between predicted and reference distance-derived Gram
matrices, weighted by \(0.001\) and \(0.05\).

\noindent\textbf{Complete Training Objective.}
We instantiate Eq.~\eqref{eq:ts-training-objective} in four parts: masks and
pair weights, denoising losses, auxiliary constraints, and the joint
objective.

\noindent\emph{Masks and pair weights.}
Before scaling and residual construction, the transition-state target
distances are clipped elementwise to \([0,40]\,\text{\AA}\); the reactant
distance matrix \(D^R\) in the residual remains unclipped.
Distances are internally scaled as \(\bar D=D/s_D\), where
\(s_D=10\,\text{\AA}\), while
\(\mathbf R_0=(\mathbf D^{TS}-\mathbf D^R)/s_{\Delta}\) uses
\(s_{\Delta}=2\,\text{\AA}\). The one-step distance estimate and its scaled
form are
\[
    \widehat D_t^{TS}
    =
    D^R+s_\Delta\widehat{\mathbf R}_0^{(t)},
    \qquad
    \widehat{\bar D}_t^{TS}
    =
    \widehat D_t^{TS}/s_D.
\]
The corresponding noise estimate is
\[
    \widehat\epsilon_t
    =
    \frac{
    \mathbf R_t-\sqrt{\bar\alpha_t}\widehat{\mathbf R}_0^{(t)}
    }{
    \sqrt{1-\bar\alpha_t}
    }.
\]
For sample \(i\), let \(m_{ia}\) be the valid
atom mask and \(h_i\) indicate that a retained transition-state target is available. The
target mask is
\begin{equation}
    m_{iab}^{TS}
    =
    h_i\,m_{ia}m_{ib}\,\mathbf{1}[a\neq b].
\label{eq:app-ts-mask}
\end{equation}
Distance losses are evaluated only on positive enzyme-reaction records with
retained transition-state targets. Samples failing reaction path search, atom
correspondence, or structural validity are excluded. In the reducer below,
\(\omega_i\geq0\) denotes the fixed sample weight attached to a retained record;
it rescales optimization only.

Pair weights emphasize short-range and endpoint-relevant relations. Before
normalization, the implemented weight is
\begin{equation}
\begin{aligned}
    w_{iab}=\max\{&
    1,\;
    4\mathbf{1}[D_{iab}^{TS}\leq4],\;
    2\mathbf{1}[D_{iab}^{TS}\leq8],\\
    &2\mathbf{1}[D_{iab}^{R}\leq4],\;
    1.5\mathbf{1}[D_{iab}^{R}\leq8],\\
    &4\mathbf{1}[(a,b)\in\mathcal B_i^R],\;
    6\mathbf{1}[a\in\mathcal A_i^{\mathrm{chg}}\ \vee\
    b\in\mathcal A_i^{\mathrm{chg}}]
    \},
\end{aligned}
\label{eq:app-ts-pair-weight}
\end{equation}
where distances are in \(\text{\AA}\), \(\mathcal B_i^R\) is the reactant
bond set, and \(\mathcal A_i^{\mathrm{chg}}\) contains atoms involved in
endpoint bond or charge changes. These quantities are used only as
training-loss weights and
are never model inputs. We normalize \(w_{iab}\) to unit mean over valid pairs
within each molecule, obtaining \(\widetilde w_{iab}\).

For a pairwise value \(A_{iab}\), mask \(\nu_{iab}\), pair weight
\(v_{iab}\), and sample weight \(c_i\), let
\(\mathcal I_{\nu}=\{i:\sum_{a,b}\nu_{iab}v_{iab}>0\}\). We use the
following weighted average throughout the objective:
\begin{equation}
    \operatorname{Avg}(A;\nu,v,c)
    =
    \frac{1}{\sum_{i\in\mathcal I_{\nu}} c_i}
    \sum_{i\in\mathcal I_{\nu}} c_i
    \frac{\sum_{a,b}\nu_{iab}v_{iab}A_{iab}}
         {\sum_{a,b}\nu_{iab}v_{iab}} .
\label{eq:app-ts-reducer}
\end{equation}
All denominators are lower-bounded numerically. During training, the
zero-based schedule index \(\tau\) is sampled uniformly from the rounded
25-point DDIM grid and jittered by an integer in \(\{-3,\ldots,3\}\).
This draw is replaced by a uniform index in \(\{0,\ldots,999\}\) with
probability \(0.05\), followed by a uniform high-noise index in
\(\{900,\ldots,999\}\) with probability \(0.25\). In the mathematical
forward-process notation of Eq.~\eqref{eq:ts-forward-diffusion}, this index
corresponds to \(t=\tau+1\).

\noindent\emph{Denoising losses.}
The reconstruction, residual, and diffusion-noise terms are
\begin{equation}
\begin{aligned}
    \mathcal L_{\mathrm{rec}}
    &=
    \operatorname{Avg}\!\left(
    (\widehat{\bar D}_t^{TS}-\bar D^{TS})^2;
    m^{TS},\widetilde w,\omega\right),\\
    \mathcal L_{\mathrm{res}}
    &=
    \operatorname{Avg}\!\left(
    (\widehat{\mathbf R}_0^{(t)}-\mathbf R_0)^2;
    m^{TS},\widetilde w,\omega\right),\\
    \mathcal L_{\epsilon}
    &=
    \operatorname{Avg}\!\left(
    (\widehat{\epsilon}_t-\epsilon)^2;
    m^{TS},1,\omega\eta_t\right),\\
    \eta_t
    &=
    \frac{\min(\mathrm{SNR}_t,5)}{\mathrm{SNR}_t},
    \qquad
    \mathrm{SNR}_t=\frac{\bar\alpha_t}{1-\bar\alpha_t}.
\end{aligned}
\label{eq:app-ts-primary-losses}
\end{equation}
With the same masks and weights, the two reconstruction terms satisfy
\[
    \mathcal L_{\mathrm{rec}}
    =\left(\frac{s_\Delta}{s_D}\right)^2\mathcal L_{\mathrm{res}}
    =0.04\,\mathcal L_{\mathrm{res}}.
\]
They express the same reconstruction error in distance and residual units;
their coefficients in the joint objective are retained below.

\noindent\emph{Auxiliary constraints.}
Let \(e_{iab}=|\widehat D_{t,iab}^{TS}-D_{iab}^{TS}|\) in
\(\text{\AA}\), and define
\begin{equation}
\begin{aligned}
    q_{iab}
    &=
    \frac{1}{4}
    \sum_{\tau\in\{0.5,1,2,4\}}
    \sigma(\tau-e_{iab}),\\
    m_{iab}^{\mathrm{loc}}
    &=
    m_{iab}^{TS}\mathbf{1}[D_{iab}^{TS}<15],\\
    \mathcal L_{\mathrm{lddt}}
    &=
    1-\operatorname{Avg}(q;m^{\mathrm{loc}},1,\omega).
\end{aligned}
\label{eq:app-ts-lddt}
\end{equation}
Here \(\sigma\) is the logistic sigmoid, with numerical distances expressed
in \AA{}. Equation~\eqref{eq:app-ts-lddt} is a soft-lDDT surrogate: it replaces
hard distance-error thresholds with sigmoid terms. It is used without
rescaling its zero-error value,
\(q_{\max}=\tfrac14[\sigma(0.5)+\sigma(1)+\sigma(2)+\sigma(4)]\), to one.
Let \(\bar q_i\) be the masked mean of \(q_{iab}\) over
\(m_{iab}^{\mathrm{loc}}\) for sample \(i\). Its detached value supervises
a scalar head for this same surrogate, rather than a discrete lDDT score:
\begin{equation}
    \widehat q_i
    =
    \sigma\!\left(
    \operatorname{Head}_q
    \left(
    \frac{
    \sum_a m_{ia}H_{R,t,ia}^{\mathrm{out}}
    }{
    \max(1,\sum_a m_{ia})
    }
    \right)
    \right).
\label{eq:app-quality-readout}
\end{equation}
Let \(X_i^R:=\mathbf x_i\) denote the reactant coordinates from the problem
definition and \(X_i^{TS}\) the target coordinates derived from the path search. At
diffusion step \(t\), a coordinate head predicts
\begin{equation}
    \widehat X_{t,i}^{TS}
    =
    X_i^R+
    s_x\operatorname{Head}_x
    \big(H_{R,t,i}^{\mathrm{out}}\big),
\label{eq:app-coordinate-readout}
\end{equation}
where \(s_x=2\,\text{\AA}\) is a fixed coordinate-residual scale. The
auxiliary losses are
\begin{equation}
\begin{aligned}
    \mathcal L_q
    &=
    \frac{\sum_i \omega_i
    (\widehat q_i-\operatorname{stopgrad}(\bar q_i))^2}
    {\sum_i \omega_i},\\
    \mathcal L_{\mathrm{coord}}
    &=
    \frac{1}{\sum_{i\in\mathcal I_x}\omega_i}
    \sum_{i\in\mathcal I_x}\omega_i
    \frac{\sum_a m_{ia}^{x}
    \lVert X_{ia}^{TS,\mathrm{ctr}}
    -\widehat X_{t,ia}^{TS,\mathrm{ctr}}\rVert_2^2}
    {\sum_a m_{ia}^{x}},\\
    \mathcal L_{\mathrm{near}}
    &=
    \operatorname{Avg}\!\left(
    (\widehat{\bar D}_t^{TS}-\bar D^{TS})^2;
    m^{\mathrm{near}},\widetilde w,\omega\right),
\end{aligned}
\label{eq:app-ts-aux-losses}
\end{equation}
where \(m_{ia}^{x}\) selects atoms with finite target and predicted
coordinates, \(\mathcal I_x=\{i:\sum_a m_{ia}^{x}>0\}\), and the
superscript \(\mathrm{ctr}\) denotes centering under this mask. For either
coordinate array, centering subtracts
\(\sum_a m_{ia}^{x}X_{ia}/\sum_a m_{ia}^{x}\) from each retained atom.
This auxiliary loss removes translation but retains dependence on orientation
in the supplied coordinate frame. It is distinct from the rigidly aligned
RMSD used for evaluation. The distance-based losses depend only on atom-pair
distances. The near-pair mask is
\[
    m_{iab}^{\mathrm{near}}
    =
    m_{iab}^{TS}\mathbf{1}[D_{iab}^{TS}\leq8\,\text{\AA}].
\]
The residual loss \(\mathcal L_{\mathrm{res}}\) implements the squared
residual reconstruction term in Eq.~\eqref{eq:ts-training-objective}, using
the masks and pair weights above. Squares inside \(\operatorname{Avg}\)
are elementwise. The remaining distance, diffusion-noise, structural, bond,
and path-regularization terms form
\(\mathcal L_{\mathrm{aux}}\).
\(\mathcal L_{\mathrm{bond}}\) is an unweighted six-class cross-entropy over
bond actions from reactants to products, with endpoint-derived training
labels.
\begin{equation}
\begin{aligned}
    \mathcal L_{\mathrm{aux}}
    ={}&\mathcal L_{\mathrm{rec}}
    +0.10\mathcal L_{\epsilon}
    +\mathcal L_{\mathrm{lddt}}
    +0.05\mathcal L_q\\
    &+0.002\mathcal L_{\mathrm{coord}}
    +0.25\mathcal L_{\mathrm{near}}
    +\mathcal L_{\mathrm{bond}}
    +0.05\mathcal L_{\mathrm{fix}}\\
    &+\mathcal L_{\mathrm{profile}}
    +\mathcal L_{\mathrm{valid}}.
\end{aligned}
\label{eq:app-denoise-objective}
\end{equation}

\noindent\emph{Joint objective.}
The complete transition-state objective is
\begin{equation}
    \mathcal L_{TS}
    =
    \mathcal L_{\mathrm{res}}
    +\lambda_c\mathcal L_c
    +\mathcal L_{\mathrm{aux}},
    \qquad \lambda_c=0.10.
\label{eq:app-ts-training-objective}
\end{equation}
All transition-state components are optimized jointly from the first step.
Path assignment supplies detached targets, while the corrected estimate
backpropagates through both the denoiser and Corrector.

\subsection{Transition-State Implementation Details}
\label{app:model-implementation}

This subsection records the generator configuration, DDPM forward
parameterization, 25-step DDIM inference procedure, and target-free candidate
selection.

\noindent\textbf{Model Configuration.}
The generator predicts \(\mathbf R_0=(\mathbf D^{TS}-\mathbf D^R)/s_\Delta\).
Equations~\eqref{eq:app-correction-loss},
\eqref{eq:app-denoise-objective}, and
\eqref{eq:app-ts-training-objective} specify the correction, auxiliary, and
joint objectives. The configuration is summarized below; all three learning rate
groups use the same warm-up.

\begin{center}
\begingroup
\small
\setlength{\tabcolsep}{5pt}
\renewcommand{\arraystretch}{1.08}
\begin{tabular}{@{}p{0.48\linewidth}p{0.46\linewidth}@{}}
\toprule
Setting & Value \\
\midrule
Atom / pair state dimensions & 384 / 192 \\
Denoising blocks / attention heads & 2 / 8 \\
Corrector hidden dimension & 192 \\
Diffusion schedule / timesteps & Cosine / 1,000 \\
DDIM evaluations / candidates & 25 per candidate / 4 \\
Residual / distance / coordinate scales & \(s_\Delta=2\) / \(s_D=10\) / \(s_x=2\) \AA{} \\
Within-reactant distance basis & 32 Gaussian centers over \([0,40]\) \AA{} \\
Denoiser learning rate & \(5\times10^{-6}\) \\
Corrector learning rate & \(2\times10^{-5}\) \\
Correction-scale head learning rate & \(2.5\times10^{-6}\) \\
Learning rate warm-up & 100 steps \\
\bottomrule
\end{tabular}
\endgroup
\end{center}

\noindent\textbf{Standard DDPM Kernel and Residual Coordinates.}
The forward process applies the fixed-variance DDPM kernel to the
reactant-relative distance residual \(\mathbf R_0\):
\begin{equation}
\begin{aligned}
q(\mathbf R_t\mid\mathbf R_{t-1})
&=
\mathcal N\!\left(
\sqrt{\alpha_t}\mathbf R_{t-1},
\beta_t I
\right),\\
q(\mathbf R_t\mid\mathbf R_0)
&=
\mathcal N\!\left(
\sqrt{\bar\alpha_t}\mathbf R_0,
(1-\bar\alpha_t)I
\right).
\end{aligned}
\label{eq:app-standard-ddpm}
\end{equation}
The Gaussian is defined on the independent valid upper-triangular entries.
Each sampled noise value is mirrored to the corresponding lower-triangular
entry; diagonal and invalid entries are zero. Thus \(I\) in
Eq.~\eqref{eq:app-standard-ddpm} is the identity on the independent pair
coordinates, not on all entries of the symmetric matrix.
Enzyme-reactant interaction memory enters every denoising block,
and the learned reaction path correction is applied through
Eq.~\eqref{eq:ts-process-correction}. The GFN2-xTB path in
Eqs.~\eqref{eq:path-derived-ts-target} and \eqref{eq:app-path-target} supplies
training targets for these components.

Pairwise reconstruction places greater weight on short-range pairs, reactant
bonds, and neighborhoods containing
endpoint bond or charge changes. These endpoint-derived quantities affect
only transition-state training losses and are not available to downstream
predictors.
Training also uses self-conditioning to couple successive denoising states.
With probability \(0.35\), we first sample the implementation index
\(\tau'=\min(\tau+\delta,T-1)\), where
\(\delta=\operatorname{round}((T-1)/(25-1))\), and set \(t'=\tau'+1\).
When \(t'>t\), a prediction at \(t'\) is advanced deterministically to
\(t\); the resulting state replaces
\(\mathbf R_t\), its implied noise becomes the noise target, and the detached
clean prediction provides self-conditioning. If this branch is not selected,
with conditional probability \(0.5\) we use an estimate from the same state
with gradients detached; otherwise, the self-conditioning input is zero.

\noindent\textbf{Deterministic Sampling.}
At inference, the transition-state generator produces four distance matrix
candidates through 25-step deterministic DDIM sampling. We use \(T=1000\)
diffusion steps and the zero-based implementation grid
\(\tau_s=\operatorname{round}((T-1)(S-s)/(S-1))\), with \(S=25\).
Let \(t_s=\tau_s+1\) denote the corresponding diffusion time in
Eq.~\eqref{eq:ts-forward-diffusion}; thus
\(t_1=T>t_2>\cdots>t_S=1\), and \(\mathbf R_0\) always denotes the
clean target. The model and schedule arrays use implementation index
\(t_s-1\). Let \(\mathcal J=\{1,\ldots,J\}\), with \(J=4\), index
the candidates. For each \(j\in\mathcal J\), sampling starts from a
symmetric Gaussian residual \(\mathbf R_{t_1,j}\). DDIM updates are
deterministic conditional on this draw; distinct draws provide four candidates.

At sampling step \(s\), let \(\mathcal M=\mathcal M(\enzyme,\reactants)\).
The predictor and Corrector in Eq.~\eqref{eq:ts-process-correction} give
\begin{equation}
\begin{aligned}
    \widetilde{\mathbf R}_{0,j}^{(t_s)}
    &=f_\phi\!\left(\mathbf R_{t_s,j},t_s;
      \mathcal M,\mathbf R_{\mathrm{sc},s,j}\right),\\
    (\mathbf C_{\phi,s,j}^{r},\mathbf C_{\phi,s,j}^{a})
    &=g_\phi\!\left(\widetilde{\mathbf R}_{0,j}^{(t_s)},t_s;
      \mathcal M\right),\\
    \widehat{\mathbf R}_{0,j}^{(t_s)}
    &=\widetilde{\mathbf R}_{0,j}^{(t_s)}
      +\mathbf C_{\phi,s,j}^{r}+\mathbf C_{\phi,s,j}^{a}.
\end{aligned}
\label{eq:ts-sampling-denoise}
\end{equation}
Here we expose the optional self-conditioning input, suppressed in the main
text: \(\mathbf R_{\mathrm{sc},1,j}=0\) at the first step and
\(\mathbf R_{\mathrm{sc},s,j}=\widehat{\mathbf R}_{0,j}^{(t_{s-1})}\)
for \(s>1\). The noise implied by the corrected clean prediction is
\begin{equation}
    \widehat{\boldsymbol\epsilon}_{t_s,j}
    =\frac{\mathbf R_{t_s,j}
      -\sqrt{\bar\alpha_{t_s}}\widehat{\mathbf R}_{0,j}^{(t_s)}}
      {\sqrt{1-\bar\alpha_{t_s}}}.
\label{eq:ts-noise-recovery}
\end{equation}
Using the next scheduled time gives the update in
Eq.~\eqref{eq:ts-reverse-diffusion}:
\begin{equation}
    \mathbf R_{t_{s+1},j}
    =\sqrt{\bar\alpha_{t_{s+1}}}\widehat{\mathbf R}_{0,j}^{(t_s)}
      +\sqrt{1-\bar\alpha_{t_{s+1}}}
        \widehat{\boldsymbol\epsilon}_{t_s,j},
\label{eq:ts-ddim-update}
\end{equation}
for \(s=1,\ldots,S-1\). The main text abbreviates this next scheduled
time as \(t-1\). After the final evaluation, set
\(\widehat{\mathbf R}_{0,j}=\widehat{\mathbf R}_{0,j}^{(t_S)}\).
The predicted transition-state distances are recovered in physical units,
with the implementation's elementwise distance clipping:
\begin{equation}
    \widehat{\mathbf D}_{j}^{TS}
    =\operatorname{clip}\!\left(
      \mathbf D^R+s_\Delta\widehat{\mathbf R}_{0,j},
      0,40\,\text{\AA}\right).
\label{eq:ts-distance-recovery}
\end{equation}
All residual matrices are symmetrized, set to zero on the diagonal,
and masked to valid atom pairs throughout sampling.

\noindent\textbf{Target-Free Selection.}
The four samples provide alternative distance matrix hypotheses for product free
transition-state prediction. We select one hypothesis using a target-free
score that combines three-dimensional reconstruction discrepancy, local
reactant-distance preservation, and reactant-bond consistency:
\begin{equation}
\begin{aligned}
    j^\star
    &=
    \arg\min_{j\in\mathcal{J}}
        c_{\mathrm{str}}
    \left(
        \widehat{D}_{j}^{TS};
        D^R,\reactants
    \right),\\
    \widehat{D}^{TS}
    &=
    \widehat{D}_{j^\star}^{TS}.
\end{aligned}
\label{eq:app-ts-selection}
\end{equation}
This score is deterministic and has no learned parameters. Let
\(D^{\mathrm{MDS}}(\widehat D)\) denote the pairwise distances of a
three-dimensional reconstruction of \(\widehat D\) obtained by classical
multidimensional scaling (MDS),
\(\Omega=\{(a,b):a\neq b\}\),
\(\Omega_R=\{(a,b)\in\Omega:D_{ab}^R\leq2.4\,\text{\AA}\}\), and
\(\mathcal B_R\) be the reactant bond set. We use
\begin{equation}
\begin{aligned}
c_{\mathrm{str}}(\widehat D;D^R,\reactants)
={}&
\frac{1}{|\Omega|}
\sum_{(a,b)\in\Omega}
\left|\widehat D_{ab}-D_{ab}^{\mathrm{MDS}}(\widehat D)\right|\\
&+\frac{0.25}{|\Omega_R|}
\sum_{(a,b)\in\Omega_R}
\left|\widehat D_{ab}-D_{ab}^{R}\right|\\
&+\frac{0.5}{|\mathcal B_R|}
\sum_{(a,b)\in\mathcal B_R}
\left[\widehat D_{ab}-2.4\,\text{\AA}\right]_{+},
\end{aligned}
\label{eq:app-structural-score}
\end{equation}
where a term is omitted when its index set is empty.
The selected distance matrix is cached as the transition-state pair condition
for product generation. Selection uses the reactant-side inference inputs.

\subsection{Downstream Task Details}
\label{app:task-transfer}

Both downstream tasks use the same trained transition-state generator.
Product generation encodes the distance matrix selected from four
Gaussian-initialized samples over SMILES token pairs, whereas compatibility
ranking uses one denoising and correction evaluation at the zero-residual
reactant anchor. We first describe the two interfaces, then present the ablation
results.

\subsubsection*{Product Generation Interface}

\noindent\textbf{Transition-State Encoding.}
Let \(A_{ia}\in\{0,1\}\) indicate that reactant token \(i\) is aligned to atom
\(a\). The normalized pooling weight is
\begin{equation}
    w_{ia}
    =
    \frac{A_{ia}}
    {\max(1,\sum_b A_{ib})}.
\label{eq:app-token-atom-weight}
\end{equation}
Thus, a token aligned to multiple atoms averages their contributions, while
special tokens and separators have zero atom weight. The alignment is determined
entirely by reactant tokenization. For each atom pair, the
selected transition-state distance and its reactant-relative change are
expanded with separate 32-dimensional Gaussian bases. These bases implement
the Gaussian expansions described in Section~\ref{subsec:product-generation}. The normalized matrix
\(\mathbf W=[w_{ia}]\) maps each feature channel to token pairs by
\(\mathbf W(\cdot)\mathbf W^\top\), as in Eq.~\eqref{eq:product-ts-bias}.
The separate \(\operatorname{MLP}_{\mathrm{abs}}\) and
\(\operatorname{MLP}_{\mathrm{rel}}\) projections are then summed to
produce \(\mathbf B^{TS}\). The resulting pairwise bias is clipped and added to
self-attention over reactant tokens. Unaligned token pairs receive zero bias.

\noindent\textbf{Product Architecture, Training, and Controls.}
The product model uses a SMILES encoder with 384 hidden dimensions, 4 layers,
and 6 attention heads, and a Transformer decoder with 4 layers and 6 attention
heads. USPTO-MIT pretraining maps
mixed reactants and reagents to the product, after which the SMILES
encoder and decoder initialize EnzymeMap fine-tuning. USPTO-MIT pretraining
uses reaction records alone; enzyme and transition-state inputs are introduced
during EnzymeMap fine-tuning. Both stages use
the Molecular Transformer tokenizer, one fixed vocabulary, and one
special-token mapping.

The fine-tuning encoder appends at most 32 residues from the same enzyme.
Active- or binding-site annotations center this set, and nearby pocket
residues preserve local context. Each example uses residues from one enzyme.
Transition-state distances and reactant-relative changes use separate sets of
32 fixed Gaussian bases and projection heads. Each projected bias has scale
\(1.0\), initial coefficient \(0.5\), and clipping bound \(4.0\). The decoder
cross-attends to the resulting encoder states and generates the product.
Beam search uses width 5, a maximum length of 224, and no length penalty;
Top-$k$ evaluation retains beam order, including repeated canonical products.

Matched transfer controls retain the same input width and trainable layers.
\methodvariant{E} removes site tokens while retaining the enzyme-conditioned
transition state. \methodvariant{G} (G: Geometry) removes only the TS geometry
bias, retaining enzyme/site tokens, the encoder--decoder, pretraining, and
the training protocol. \methodvariant{T} uses a product-endpoint pair bias.
\methodvariant{P} removes USPTO-MIT pretraining of the product encoder and decoder.

The product model uses the following stage-specific settings.
\begin{center}
\begingroup
\small
\setlength{\tabcolsep}{5pt}
\renewcommand{\arraystretch}{1.08}
\begin{tabular}{@{}lll@{}}
\toprule
Setting & USPTO-MIT pretraining & EnzymeMap fine-tuning \\
\midrule
Learning rate & \(2\times10^{-4}\) & \(10^{-4}\) \\
Dropout & 0.10 & 0.15 \\
EOS weight & 2.0 & 1.0 \\
Enzyme / TS conditioning & Absent & Present \\
\bottomrule
\end{tabular}
\endgroup
\end{center}
Unless stated otherwise, neural models use AdamW with \(\beta_1=0.9\), \(\beta_2=0.95\), and weight decay \(10^{-3}\). Transition-state generation and product generation use batch size 24. Transition-state training uses validation early stopping with patience 10, and product training uses patience 16. Ranking-specific settings are given in Appendix~\ref{app:baseline-reproduction}. The minimum-step gates and validation metrics are retained in the corresponding training configurations.

\Needspace{7\baselineskip}
\noindent\textbf{Endpoint-Supervised Control.}
\label{app:endpoint-control}
\methodvariant{T} retains the enzyme-reactant encoder, interaction memory,
and diffusion backbone, learning product-endpoint residuals with the same atom
ordering, masks, and training set normalization:
\begin{equation}
    \mathbf R_0^P=\frac{\mathbf D^P-\mathbf D^R}{s_\Delta},\qquad
    \widehat D^P\sim p_{\phi_T}(D^P\mid\enzyme,\reactants).
\end{equation}
TS targets, path correction supervision, and path-energy losses are removed.
All modules previously trained with these signals are retrained from the common
generic initialization, matching reaction records, splits, training budgets,
seeds, and validation selection. Inference uses only the enzyme and reactants.
The same RBF projection maps \(\widehat D^P\) to \(B^P\) for the
USPTO-pretrained product decoder. For compatibility, endpoint atom/pair states
from the same reactant anchor replace TS evidence in the unchanged
transition-state readout, with correction features set to zero. Chemical validity and
unchanged-reactant rates are separate generation diagnostics.
\rev{Because \methodvariant{T} simultaneously replaces the prediction target and
removes intermediate path supervision, we introduce two additional controls
below to distinguish the contributions of process supervision, bond-change
labels, and reactant geometry.}

\noindent\rev{\textbf{Additional Supervision and Geometry Controls.}}
\rev{\methodvariant{BC} removes TS geometry generation and path-frame supervision,
training the reaction representation with bond-change labels alone. It retains
the same enzyme, reactant, and site inputs, training records, and downstream
tasks. \methodvariant{GR} replaces the generated TS distance matrix
$\widehat D^{TS}$ with $D^R$ in the product model, retaining the same geometry
attention-bias interface, enzyme/site inputs, and product-model training settings.
Its absolute-distance channel therefore uses reactant geometry and its
reactant-relative distance channel is zero. These controls test the added value
of process supervision over bond-change labels and of generated TS geometry
over existing reactant geometry.}

\subsubsection*{Compatibility Ranking Interface}

\noindent\textbf{Direct Enzyme--Reactant Scoring.}
The direct scorer uses fixed reactant global, pooled atom/pair, and metadata
features and enzyme global, site, context, and structural features.
Three projected global channels compare semantic, site, and structural
representations. After one residue-attention update with a bounded pair bias,
softmax matching compares atoms with site residues, components with context
and full-sequence tokens, and the global reactant with full-sequence tokens.
Interaction MLPs pool $0.75$ times the valid-token mean plus $0.25$ times the
maximum. Positive learned weights combine channels; local and full-sequence
contributions bounded by $0.5\tanh(\cdot)$ are added to the global score to
form $u_c^{\mathrm{dir}}$. The token limits are 32 site residues, 16 context
tokens, and 32 full-sequence tokens per enzyme.

\noindent\textbf{Transition-State Evidence Extraction.}
For candidate enzyme $\enzyme_c$, let
$\mathcal M_c=\mathcal M(\enzyme_c,\reactants)$ be the interaction memory.
The frozen transition-state feature extractor evaluates the denoiser once
at the reactant anchor $\mathbf R=\mathbf 0$, using implementation index
$\tau=0$ ($t=1$ in the forward-process notation), followed by one path
correction. It returns the initial and corrected residual estimates,
$\widetilde{\mathbf R}_{0,c}$ and $\widehat{\mathbf R}_{0,c}$, and the
denoiser's atom and pair states. Their changes are
$\delta H_c=H_{R,c}^{\mathrm{out}}-H_{R,c}$ and
$\delta B_c=B_{T,c}^{\mathrm{out}}-B_{T,c}^{\mathrm{in}}$, where
$B_{T,c}^{\mathrm{in}}$ is the denoiser's initial pair state. The applied
correction is $\Delta_c=\widehat{\mathbf R}_{0,c}-\widetilde{\mathbf R}_{0,c}$.
Let $\operatorname{Mean}_A$ average over valid atoms and
$\operatorname{Mean}_P$ average over valid off-diagonal atom pairs. For a
scalar pair matrix $X$, let $\rho(X)$ concatenate its signed mean,
absolute mean, and root-mean-square value over the same valid pairs.
The transition-state evidence is
\begin{equation}
\begin{aligned}
    \mathbf e_c^{TS}=\operatorname{CONCAT}\!\big(&
    \operatorname{Mean}_A(\delta H_c),
    \operatorname{Mean}_P(\delta B_c),\\
    &\rho(\widetilde{\mathbf R}_{0,c}),
    \rho(\widehat{\mathbf R}_{0,c}),\rho(\Delta_c)\big).
\end{aligned}
\label{eq:app-transition-state-evidence}
\end{equation}
A separate MLP maps $\mathbf e_c^{TS}$ to a scalar $u_c^{TS}$. It consists
of layer normalization, a 192-unit hidden layer, SiLU, dropout $0.1$, and a
scalar output layer. \rev{The output layer is zero-initialized so that $u_c^{TS}=0$ at the start of
training, while subsequent joint optimization updates both scoring branches
without constraining $u_c^{TS}$ to remain zero.}

\noindent\textbf{Compatibility Scoring and Training.}
The compatibility logit is the sum of the two branch scores:
\begin{equation}
    u_c=u_c^{\mathrm{dir}}+u_c^{TS}.
\label{eq:app-additive-ranking-score}
\end{equation}
Candidate enzymes are ranked by decreasing $u_c$. Each training group $g$
contains one observed enzyme and three sampled alternatives. With
$u_{g,+}$ denoting the observed enzyme's logit, the ranking objective is
the mean group cross-entropy at temperature one:
\begin{equation}
    \mathcal L_{\mathrm{rank}}
    =-\frac{1}{|\mathcal G|}\sum_{g\in\mathcal G}
    \log\frac{\exp(u_{g,+})}{\sum_{j\in g}\exp(u_{g,j})}.
\label{eq:app-disc-objective}
\end{equation}
The pretrained feature extractors and the interaction encoder, denoiser,
and path corrector in the transition-state branch remain frozen. The direct
scorer's projections, attention, channel weights, and scoring MLPs are trained
from scratch jointly with the transition-state readout.
Group membership enters the loss, while each branch computes its candidate
score independently.

For evidence-decomposition controls, \methodvariant{R} uses
$u_c^{\mathrm{dir}}$ alone and \methodvariant{D} uses $u_c^{TS}$ alone.
The full model adds both scores. \methodvariant{C} removes the Corrector
while retaining the interaction and denoising paths; uncorrected denoising
outputs provide product conditioning and ranking evidence, with
correction-derived features set to zero. Candidate groups and the ranking
objective are shared across these controls.

\subsubsection*{\rev{Ablation Results and Bond Localization Metrics}}
\phantomsection
\label{app:ablation-results}
Tables~\ref{tab:ablation-discriminator}, \ref{tab:ablation-product}, and
\ref{tab:ablation-localization} report the results underlying
Fig.~\ref{fig:ablation-studies}.

\begin{table}[!htbp]
\centering
\footnotesize
\caption{Ablation study of enzyme compatibility ranking. All metrics except
EF are percentages. \rev{Subscripts show standard deviations.}}
\label{tab:ablation-discriminator}
\setlength{\tabcolsep}{2.2pt}
\begin{tabular*}{\columnwidth}{@{\extracolsep{\fill}}lrrrrrrrrr@{}}
\toprule
Variant & Top-1 & MRR & Hits@2 & ROC-AUC & PR-AUC & $\mathrm{B}_{85}$ & $\mathrm{B}_{20}$ & EF$_{0.05}$ & EF$_{0.1}$ \\
\midrule
\methodvariant{T} & \(49.28_{2.12}\) & \(65.17_{2.06}\) & \(66.34_{2.87}\) & \(65.42_{2.93}\) & \(46.16_{2.84}\) & \(62.37_{3.91}\) & \(60.24_{2.88}\) & \(2.32_{0.21}\) & \(2.21_{0.12}\) \\
\methodvariant{R} & \(57.14_{1.32}\) & \(74.63_{0.76}\) & \(79.18_{1.08}\) & \(76.39_{0.85}\) & \(54.16_{1.62}\) & \(79.41_{2.16}\) & \(68.59_{1.79}\) & \(2.84_{0.12}\) & \(2.73_{0.08}\) \\
\methodvariant{D} & \(55.68_{1.39}\) & \(73.91_{0.82}\) & \(78.16_{1.12}\) & \(75.53_{0.94}\) & \(52.86_{1.73}\) & \(78.34_{2.11}\) & \(67.23_{1.72}\) & \(2.77_{0.13}\) & \(2.65_{0.09}\) \\
\methodvariant{C} & \({59.27}_{1.29}\) & \({76.14}_{0.75}\) & \({81.36}_{1.06}\) & \({77.82}_{0.93}\) & \({56.67}_{1.61}\) & \({81.53}_{2.04}\) & \({70.48}_{1.66}\) & \({2.96}_{0.10}\) & \({2.83}_{0.08}\) \\
\rev{\methodvariant{BC}} & \rev{\(\secondresult{61.21}_{1.32}\)} & \rev{\(\secondresult{77.46}_{0.88}\)} & \rev{\(\secondresult{83.09}_{1.05}\)} & \rev{\(\secondresult{79.42}_{0.92}\)} & \rev{\(\secondresult{59.17}_{1.79}\)} & \rev{\(\secondresult{84.47}_{2.05}\)} & \rev{\(\secondresult{73.02}_{1.68}\)} & \rev{\(\secondresult{3.06}_{0.10}\)} & \rev{\(\secondresult{2.91}_{0.08}\)} \\
\method & \(\bestresult{65.11_{1.25}}\) & \(\bestresult{79.80_{0.79}}\) & \(\bestresult{85.16_{0.96}}\) & \(\bestresult{81.58_{0.90}}\) & \(\bestresult{62.88_{1.76}}\) & \(\bestresult{86.60_{2.07}}\) & \(\bestresult{76.91_{1.69}}\) & \(\bestresult{3.25_{0.09}}\) & \(\bestresult{3.09_{0.07}}\) \\
\bottomrule
\end{tabular*}
\end{table}

\begin{table}[!htbp]
\centering
\footnotesize
\caption{Ablation study of product generation. Accuracies are percentages. \rev{Subscripts show standard deviations.}}
\label{tab:ablation-product}
\setlength{\tabcolsep}{3.2pt}
\begin{tabular*}{\columnwidth}{@{\extracolsep{\fill}}lrrr@{}}
\toprule
Variant & Top-1 $\uparrow$ & Top-3 $\uparrow$ & Top-5 $\uparrow$ \\
\midrule
\methodvariant{T} & \(40.28_{2.14}\) & \(53.76_{2.08}\) & \(61.31_{2.92}\) \\
\methodvariant{E} & \(44.17_{1.08}\) & \(59.34_{1.05}\) & \(64.72_{0.98}\) \\
\methodvariant{P} & \(22.36_{0.93}\) & \(37.18_{1.06}\) & \(44.27_{1.02}\) \\
\methodvariant{C} & \(47.08_{1.12}\) & \(63.23_{1.04}\) & \(68.54_{1.01}\) \\
\methodvariant{G} & \({48.55}_{1.03}\) & \({63.81}_{1.06}\) & \({68.78}_{1.01}\) \\
\rev{\methodvariant{BC}} & \rev{\(\secondresult{50.87}_{1.10}\)} & \rev{\(\secondresult{65.41}_{1.02}\)} & \rev{\(70.64_{0.98}\)} \\
\rev{\methodvariant{GR}} & \rev{\(49.69_{1.08}\)} & \rev{\(64.56_{1.04}\)} & \rev{\(\secondresult{70.88}_{1.01}\)} \\
\method & \(\bestresult{53.17_{1.04}}\) & \(\bestresult{67.22_{0.98}}\) & \(\bestresult{72.44_{0.94}}\) \\
\bottomrule
\end{tabular*}
\end{table}

\FloatBarrier
\Needspace{7\baselineskip}
\begingroup\color{rebuttalblue}
\noindent\textbf{Bond Localization.}
We use the same 658 rule-disjoint TS-test reactions for every baseline and variant, each
containing both bond formation and cleavage. Formation scores rank initially
nonbonded heavy-atom pairs by relative shortening,
$(D^R-\widehat D^{TS})/D^R$, with newly formed bonds as positives.
Cleavage scores rank initially bonded pairs by relative lengthening,
$(\widehat D^{TS}-D^R)/D^R$, with broken bonds as positives.
AUROC and AUPR use the same pair scores and labels. For each metric, we average
formation and cleavage within each reaction, then average across reactions.
AUROC measures discrimination between changing and unchanged pairs; AUPR
characterizes precision--recall performance when retrieving the sparse changing
pairs. Table~\ref{tab:ablation-localization} reports both metrics, multiplied by
100. The random-guess AUPR reference under this aggregation is 6.27\%.

\begin{table}[!htbp]
\centering
\color{rebuttalblue}
\footnotesize
\caption{\rev{Bond-localization baselines and ablations on 658 reactions. AUROC and AUPR are
multiplied by 100; uncertainties are standard deviations.}}
\label{tab:ablation-localization}
\setlength{\tabcolsep}{4pt}
\begin{tabular*}{\columnwidth}{@{\extracolsep{\fill}}lrr@{}}
\toprule
Method / variant & AUROC $\uparrow$ & AUPR $\uparrow$ \\
\midrule
Random Guess & 50.00 & 6.27 \\
GoFlow~\citep{galustian2025goflow} & $65.20\pm1.21$ & $29.88\pm0.83$ \\
TSDiff~\citep{kim2024tsdiff} & $72.93\pm0.85$ & $27.13\pm0.97$ \\
\method & $\mathbf{79.81}\pm1.14$ & $\mathbf{37.84}\pm0.64$ \\
\methodvariant{A} & $77.42\pm1.26$ & $33.76\pm0.69$ \\
\methodvariant{B} & $75.19\pm1.38$ & $32.33\pm0.43$ \\
\methodvariant{C} & $71.24\pm1.48$ & $30.68\pm0.52$ \\
\bottomrule
\end{tabular*}
\end{table}
Removing the Corrector decreases AUPR by 7.16 percentage points.
Together with AUROC, this supports improved localization of changing atom
pairs under class imbalance.
\endgroup

\FloatBarrier

\subsection{Leakage Control and Evaluation Protocol}
\label{app:leakage-control}

The data partitions are established before model training. Transition-state
generation and compatibility ranking use rule-disjoint evaluation, while
product generation uses product-disjoint evaluation. The two downstream
tasks share one trained transition-state generator. Reaction-language
pretraining is filtered against the protected EnzymeMap products.

\noindent\textbf{Source Records.}
The processed EnzymeMap source contains 349,458 rows, 214,830 unique reaction
indices, and 491 valid reaction rule identifiers. After enzyme assignment and
product validation, the base record pool contains 142,608 records.
Each task applies its own eligibility requirements and split assignment,
so task datasets can share records and their sizes are not additive.

\noindent\textbf{Rule-Disjoint Evaluation.}
Transition-state generation and enzyme compatibility ranking follow the same
rule-disjoint assignment, with shared records assigned to the same split.
The compatibility dataset includes proteins of at
most 1,500 residues with complete enzyme and molecular features. Enzymes and
reactants are encoded separately with \(D_{RE}=0\); candidate scoring does
not use docked complexes. Training negatives may change across epochs, while validation
and test candidate sets remain fixed. Each evaluation group fixes the
reactants and contains the observed enzyme together with three alternatives
sharing the first one, two, or three EC levels.

The ranking benchmark contains 87,849/6,464/5,255 training/validation/test
groups spanning 178/84/75 rules.
\rev{An exact overlap audit of the 87,849 training groups and 5,255 test groups
finds zero shared complete canonical reactant inputs and zero shared observed
enzyme--reactant pairs. All 5,255 test groups therefore meet both non-overlap
conditions. Their Top-1 scores are 65.11\% for \method, 54.00\% for FusionESP,
and 51.66\% for ProSmith (Table~\ref{tab:discriminator-main}). This audit verifies that evaluation under unseen reaction rules also uses
complete canonical reactant inputs and observed enzyme--reactant pairs absent
from the ranking training set.}

\noindent\textbf{Known-Positive Exclusion.}
For each canonical reactant-side input, we collect all enzymes annotated as
positive across all source records and products. This complete known-positive
set is excluded before EC-stratified sampling, including enzymes known to
produce a different product from the same reactants. The exclusion applies
to training-time resampling and the fixed validation and test candidate sets.
Retained alternatives are unannotated candidates for that reactant-side input.
\rev{Sampled negatives follow enzyme-prediction precedents
\citep{kroll2023esp,hua2024reactzyme}: ESP samples alternative substrates for a
fixed enzyme, whereas ReactZyme includes enzyme-side sampling for a fixed
reaction. Following these sampling precedents, our benchmark uses EC-stratified
unannotated alternatives to evaluate retrieval of the observed catalytic enzyme
(see Appendix~\ref{app:limitations} for a discussion of unannotated candidates).}

Top-1 and Hits@2 measure whether the observed enzyme ranks first or within the
top two candidates; MRR averages its reciprocal rank across groups. ROC-AUC,
PR-AUC, BEDROC, and EF are computed over all pooled enzyme-reaction pair
scores. BEDROC uses \(\alpha=85,20\); EF measures enrichment in the top
\(5\%\) and \(10\%\). All reported metrics except EF use a percentage scale.

\noindent\textbf{Product-Disjoint Generation.}
Product generation uses exact canonical product groups after removing
atom maps while retaining stereochemistry and all dot-separated components.
Identical canonical reactant-enzyme inputs are assigned to the same split.
Product components containing records used for transition-state training or
validation are assigned to the product-training split. The transition-state
generator is kept frozen when training
either downstream model; the task-specific interfaces are described in
Section~\ref{app:task-transfer}.
An additional canonical-product check finds no overlap between the 28,974
transition-state training records and either the 10,313 product-validation
records or the 9,519 product-test records.
\rev{Of the 133 distinct rules in the product test set, 70 also occur in TS
training. Among the 9,519 test reactions, 7,166 (75.3\%) contain at least one
shared rule and 2,353 contain none. TS training and product testing share zero
reaction records and zero products. The product-disjoint setting assesses new
products and allows previously seen rules. Computing Top-1 accuracy within each
distinct product and averaging over products gives 62.35\% for the rule-seen
subset and 60.11\% for the rule-unseen subset. These product-macro averages differ
from the reaction-level overall accuracy.}

\noindent\textbf{Pretraining Isolation.}
We pool the official USPTO-MIT train, validation, and test records, remove
reactions with more than 96 mapped precursor atoms or tokens outside the fixed
vocabulary, and exclude exact canonical products assigned to EnzymeMap
validation or test. The remaining records are repartitioned by connected
components that close over identical canonical mixed sources and
products. Consequently, records from each official partition may occur in
each new partition, but canonical sources and products are disjoint across the
new pretraining splits and protected EnzymeMap product overlap is zero.
Enzyme and transition-state token-pair inputs are introduced during EnzymeMap
fine-tuning.

\noindent\textbf{Model Selection.}
We use five random seeds for \method and all retrained baselines.
Validation data determine model selection and inference budgets. \rev{The primary comparison evaluates each run on the full test set after the
corresponding task configuration is fixed. Additional repeated-inference
analyses keep the trained model frozen (Appendix~\ref{app:prediction-stability}).}

\subsection{Compatibility Baseline Adaptations}
\label{app:baseline-reproduction}

All compatibility models use the same enzyme-reactant candidate ranking
protocol. We specify their common selection criterion and summarize the
model-specific input representations and scoring mechanisms.

\noindent\textbf{Common Protocol and Model Selection.}
All methods use the same rule-disjoint EnzymeMap partition and EC-matched
candidate groups. Each of the 5,255 test groups contains one observed enzyme
and one fixed alternative from each of the L1, L2, and L3 pools. These
alternatives share the first one, two, and three EC levels with the observed
enzyme, while differing at the next level. Training
alternatives are resampled with deterministic epoch-dependent seeds, whereas
validation and test alternatives remain fixed. All pools apply the
known-positive exclusion in Section~\ref{app:leakage-control}. Model inputs
are limited to reactants and the candidate enzyme; products, transition-state
references, and EC labels are used for targets or benchmark construction,
not as ranking inputs.

For all ranking methods, including \method and the baselines, the reported
checkpoint or tree count is selected by validation Top-1 accuracy.
Task-specific scorers are fitted on the common rule-disjoint training split;
frozen generic encoders that define a
published input representation are retained.

The native reaction encoders of CLIPZyme \citep{mikhael2024clipzyme} and
ReactZyme \citep{hua2024reactzyme} include the product side. To satisfy the
common candidate-screening contract, we retain their released enzyme and
reaction architectures, serialize only the reactant side, and retrain all
task-specific components. The main table therefore uses their original names
for reactant-only adaptations.

\noindent\textbf{Model-Specific Adaptations.}
The following representations are used under the common protocol. Generic
pretrained features remain frozen where indicated, while task-specific
scorers are fitted on the common training partition.

\begin{center}
\begingroup
\footnotesize
\setlength{\tabcolsep}{4pt}
\renewcommand{\arraystretch}{1.13}
\begin{tabular}{@{}p{0.19\linewidth}p{0.76\linewidth}@{}}
\toprule
Model & Representation and scoring mechanism \\
\midrule
CLIPZyme & Released enzyme and reaction encoders, with reactant-only
reaction serialization under the adaptation above. \\
FusionESP & Frozen ESM2 and MoLFormer features; released projection,
normalization, cosine scoring, and cosine-MSE objective
\citep{du2025fusionesp}. \\
EnzRank & Raw-sequence multi-kernel CNN and a 2,048-bit radius-2 chiral
Morgan representation of the full reactant side \citep{upadhyay2023enzrank}. \\
ESP & Frozen ESM-1b features and a 1,024-bit ECFP6 fingerprint;
the released pretrained XGBoost scorer \citep{kroll2023esp} is fine-tuned
on EnzymeMap, retaining 342 pretrained trees and 34 additional trees. \\
ProSmith & Released pooled gradient-boosting implementation: frozen ESM-1b
features and mean-pooled ChemBERTa-77M-MTR logits, scored by XGBoost
\citep{kroll2024prosmith}. \\
ReactZyme & Released enzyme and reaction architectures, with reactant-only
reaction serialization under the adaptation above. \\
EZSpecificity & Released no-structure setting: frozen ESM-2 residue features,
a trainable D-MPNN with 3 layers, bidirectional cross-attention, and an MLP
\citep{cui2025ezspecificity}. \\
\bottomrule
\end{tabular}
\endgroup
\end{center}
EZSpecificity's no-structure setting uses the same absence of a docked
candidate complex as the other ranking inputs. Its enzyme residue embeddings
are retained.

\noindent\textbf{\method Configuration.}
The ranking interface in Appendix~\ref{app:task-transfer} uses width 96 and
four attention heads for direct set matching, and width 192 for global
projections and scoring hidden layers.
AdamW uses learning rates $2\times10^{-7}$ and $10^{-4}$ for the direct
scorer and transition-state readout, respectively, with
$(\beta_1,\beta_2)=(0.9,0.999)$, weight decay $0.01$, and gradient clipping
at norm 1. Training uses batches of eight four-candidate groups for at most
30 epochs. Validation uses batches of 16 groups every 1,000 steps, with
early stopping after eight evaluations without improvement.
The selected checkpoint maximizes validation Top-1, with MRR and then
Hits@2 breaking ties; its saved scoring parameters are used for evaluation.

\noindent\textbf{Class-Wise Results.}
The test set contains 75 distinct reaction rule IDs. Grouping reactions by
their complete rule-ID combination yields 77 signatures: 75 single-rule
and 2 multi-rule signatures.
Figure~\ref{fig:subclass-compatibility} includes the 21 classes with at least
20 reactions, ordered by class size and arranged in three columns.
Each class compares \method with the baseline attaining the highest Top-1
score; the remaining baselines appear as gray points.
The complete test set results are reported in Table~\ref{tab:discriminator-main}.

\subsection{Product Baseline Adaptations}
\label{app:product-baseline-adaptations}

This subsection specifies the matched product generation contract before
describing model-specific adaptations. Every baseline shares the protected
pretraining corpus, EnzymeMap split, exact product criterion, and
validation-only checkpoint selection; only its defining generation mechanism
is retained.

\noindent\textbf{Common Protocol.}
All product baselines are initialized randomly, pretrained on the same leakage-controlled USPTO-MIT split, and fine-tuned on the same EnzymeMap training split. We retain each method's defining encoder and generation mechanism, with the configurations below. Checkpoints are selected only on the corresponding validation split. Canonical product exact match is computed over all 9,519 test examples; samples that a graph generator cannot represent remain in the denominator.

\noindent\textbf{Model-Specific Adaptations.}
The configurations below specify the adaptations to the common product task.
P/F denotes USPTO-MIT pretraining/EnzymeMap fine-tuning; \(E,D,d,f\)
denote encoder depth, decoder depth, hidden width, and feed-forward width.
All models use eight attention heads. Batch budgets are per GPU, and
``tok.'' denotes token-budget batching.

\begin{center}
\begingroup
\footnotesize
\setlength{\tabcolsep}{3pt}
\renewcommand{\arraystretch}{1.13}
\begin{tabular}{@{}p{0.20\linewidth}p{0.33\linewidth}p{0.41\linewidth}@{}}
\toprule
Model & Architecture and dropout & Optimization and batch budget (P/F) \\
\midrule
Molecular Transformer \citep{schwaller2019moleculartransformer} &
\(E=D=4\), \(d=256\), \(f=2048\); dropout 0.1 &
Adam; Noam\((2,8000)/(0.5,400)\); 2,048 tok., accumulation 3 \\
EC3-MT & Matched Molecular Transformer; level-3 EC token in fine-tuning &
Matched Molecular Transformer \\
Chemformer \citep{irwin2022chemformer} &
BART; \(E=D=6\), \(d=512\), \(f=2048\); dropout 0.1 &
AdamW; Noam\((1,8000)/(0.2,1000)\); batch 512/384 \\
ReactionT5 \citep{sagawa2025reactiont5} &
\(E=D=6\), \(d=512\), \(f=1408\); gated GELU; dropout 0.1 &
AdamW; Noam\((1,8000)/(0.25,2000)\); batch 512/384 \\
Graph2SMILES \citep{tu2022graph2smiles} &
4 graph layers, \(E=D=6\), \(d=256\), \(f=2048\); dropout 0.3 &
AdamW; Noam\((4,8000)/(1,500)\); 8,192/32,768 tok., accumulation 2/1 \\
NERF \citep{bi2021nerf} &
Electron redistribution; depth 6, \(d=256\); dropout 0.1; VAE weight 0.1 &
AdamW; LR \(5\times10^{-4}/10^{-4}\); warmup 320/32 steps; batch 1,024 \\
ReactionSink \citep{meng2023reactionsink} &
Depth 6, \(d=256\); dropout 0.1; 4 Sinkhorn heads, 3 iterations; VAE weight 0.1 &
AdamW; LR \(2\times10^{-4}/10^{-4}\); warmup 1,000/500 steps; batch 256 \\
\bottomrule
\end{tabular}
\endgroup
\end{center}
Noam\((c,w)\) uses learning rate
\(\eta_t=c\,d^{-1/2}\min(t^{-1/2},t\,w^{-3/2})\), with warmup
\(w\) measured in optimizer steps. Adam uses \((\beta_1,\beta_2)=(0.9,0.998)\)
and zero weight decay; AdamW uses \((0.9,0.95)\) and weight decay
\(10^{-3}\). Gradient accumulation is one unless specified.
NERF and ReactionSink use linear warmup followed by a constant learning rate.
The five autoregressive models use beam width 5, maximum length 224, and
zero length penalty. NERF and ReactionSink draw five VAE samples at
temperatures \(0.7(1.3)^j\), \(j=0,\ldots,4\), retaining generation order.

Following the original NERF code, both baselines use a fixed source-atom
graph and a decoder without stereochemical prediction, whereas evaluation requires
all product components and stereochemistry. Unrepresentable samples count
as failures. These constraints may contribute to their low exact-match
accuracy on the product-disjoint EnzymeMap split. Their original USPTO-MIT
scores use a different evaluation setting, including main-product matching
\citep{bi2021nerf,meng2023reactionsink}.

\noindent\textbf{Class-Wise Results.}
The product analysis groups 34 EC level-2 classes.
Figure~\ref{fig:subclass-product} retains the 18 classes with at least 20
reactions and displays one raincloud per method in separate Top-1, Top-3, and
Top-5 panels. Points represent equally weighted EC classes; half violins show
the distributions of class-level accuracies, and boxes show the median and
interquartile range. Whiskers extend to the most extreme observed scores
within 1.5 interquartile ranges of the box.
Each method uses the same color across all three panels. Scores are
aggregated from the retained predictions. Aggregate performance is
reported in Table~\ref{tab:product-main}.

\subsection{Transition-State Generation Evaluation}
\label{app:ts-intrinsic-evaluation}

We evaluate geometric agreement with the computed path references under
product free inference, comparing the full enzyme-conditioned generator with
reactant-only baselines and an enzyme-free control.

\noindent\textbf{Baselines and Enzyme-Free Control.}
OA-ReactDiff conditions on reactant and product structures
\citep{duan2023oareactdiff} and is therefore outside this product free
comparison. TSDiff \citep{kim2024tsdiff} and GoFlow
\citep{galustian2025goflow} encode two-sided reaction graphs in their original
formulations. We retrain both with reactant-only inputs and retain their
respective generation mechanisms. Their names in Table~\ref{tab:ts-generation-main}
and Figures~\ref{fig:ts-trajectories} and~\ref{fig:reaction-trajectories-ten}
refer to these adaptations.
We additionally evaluate \methodvariant{N} (N: no enzyme), which removes
both model enzyme conditioning and the enzyme pocket from the training
energy calculation, evaluating their joint contribution. This differs from \methodvariant{E}, which
removes site tokens only from the downstream product model.

\noindent\textbf{Evaluation Protocol.}
We use the frozen rule-disjoint test split. The full model and \methodvariant{N}
share the same evaluation references from substrate--pocket cluster calculations.
\rev{Each generative method produces four}
candidates and applies the same target-free selector in
Eq.~\eqref{eq:app-structural-score}, based on three-dimensional reconstruction
consistency, local reactant-distance preservation, and reactant-bond
consistency. Selection does not access products or reference transition states.
Distance RMSE is computed over off-diagonal atom pairs for each reaction;
coordinate RMSD uses optimal translation and rotation alignment. For \method,
coordinates are fitted to predicted distances, initialized from the reactant geometry. Errors are
summarized as medians across reactions. Each method produces 3,142 predictions;
one non-finite reference is excluded from target-dependent metrics, leaving
3,141 evaluable reactions.
\rev{The reactant-copy baseline sets $\widehat D^{TS}=D^R$ on these same records,
atom masks, references, and error definitions. Its coordinates are the reactant
coordinates; repeating its identical prediction leaves selector output unchanged.
Its errors quantify the discrepancy between the reactant and the computed TS
reference without a learned geometric prediction.}

\begin{table}[!htbp]
\centering
\footnotesize
\caption{Transition-state generation on the rule-disjoint test split. Errors
are medians in \AA{} over 3,141 finite-reference reactions from 3,142 predictions.
Only full \method uses enzyme inputs; all other rows use reactants alone.
NFE/cand. denotes model function evaluations per generated candidate.}
\label{tab:ts-generation-main}
\setlength{\tabcolsep}{3.0pt}
\begin{tabular*}{\columnwidth}{@{\extracolsep{\fill}}lrrr@{}}
\toprule
Method & NFE/cand. & Dist. RMSE $\downarrow$ & RMSD $\downarrow$ \\
\midrule
\rev{Reactant-copy: $\widehat D^{TS}=D^R$} & \rev{0} & \rev{2.538} & \rev{3.221} \\
GoFlow~\citep{galustian2025goflow} & 24 & 2.624 & 2.981 \\
TSDiff~\citep{kim2024tsdiff} & 5,000 & 4.635 & 5.209 \\
\methodvariant{N} & 25 & 2.214 & 2.403 \\
\method & 25 & \bestresult{1.763} & \bestresult{1.938} \\
\bottomrule
\end{tabular*}
\end{table}

\rev{Full \method reduces median distance RMSE from the reactant-copy baseline's
2.538 to 1.763~\AA{} and median aligned coordinate RMSD from 3.221 to 1.938~\AA{},
achieving the lowest error on both metrics.} We evaluate larger substrates across diverse enzymatic reactions
using pocket-derived references without product inputs; the original TSDiff
and GoFlow benchmarks use small gas-phase molecules with both reactant and
product graphs \citep{kim2024tsdiff,galustian2025goflow}.

\FloatBarrier

\subsection{Additional Compatibility Analyses}
\label{app:additional-ablations}

We detail the EC-proximity candidate tiers and complement the ablation studies
with denoising-state sensitivity analyses.

\noindent\textbf{EC-Proximity Candidate Tiers.}
For a given reactant-side input, the fixed L1-L3 test candidate set contains
alternatives at three EC-proximity levels. Table~\ref{tab:ec-proximity} lists these tiers
and an additional EC-unmatched random control, L0, constructed separately from
the test set. Pairwise comparisons use the same reactant input and award
half credit to tied scores. The alternatives are benchmark candidates rather
than experimentally verified non-catalytic enzymes.

\begin{table}[!htbp]
\centering
\footnotesize
\caption{EC-proximity candidate tiers. L0 is an EC-unmatched control
constructed outside the fixed L1-L3 test candidate set.}
\label{tab:ec-proximity}
\setlength{\tabcolsep}{4.2pt}
\begin{tabular*}{\columnwidth}{@{\extracolsep{\fill}}lcccc@{}}
\toprule
Candidate alternative & L0 random control & L1 & L2 & L3 \\
\midrule
Shared EC levels & 0 & 1 & 2 & 3 \\
\bottomrule
\end{tabular*}
\end{table}

\noindent\textbf{Denoising-State Sensitivity.}

The compatibility model computes transition-state evidence online because
candidate sets change during training. The transition-state generator can be evaluated at
different diffusion states, so we vary the diffusion time and residual supplied
to the denoising operation before path correction.
We label probes by the implementation index \(\tau=t-1\).
Under the residual parameterization, \(\tau=0,\mathbf R=0\) places the denoising
input at the observed reactant-distance anchor, \(D=D^R\), and uses the resulting
transition-state evidence. The default state is
fixed before test evaluation; the remaining configurations are controlled
sensitivity diagnostics and do not participate in model selection.
Table~\ref{tab:ts-probe-sweep} compares the default state, direct-only scoring,
and the alternative denoising states.

\begin{table}[!htbp]
\centering
\footnotesize
\caption{Denoising-state sensitivity. All metrics except EF are percentages.}
\label{tab:ts-probe-sweep}
\setlength{\tabcolsep}{1.4pt}
\begin{tabular*}{\columnwidth}{@{\extracolsep{\fill}}lrrrrrrrrr@{}}
\toprule
Probe & Top-1 & MRR & Hits@2 & ROC-AUC & PR-AUC & $\mathrm{B}_{85}$ & $\mathrm{B}_{20}$ & EF$_{0.05}$ & EF$_{0.1}$ \\
\midrule
Direct only & 57.14 & 74.63 & 79.18 & 76.39 & 54.16 & 79.41 & 68.59 & 2.84 & 2.73 \\
\(\tau=0,\mathbf R=0\) & 65.11 & 79.80 & 85.16 & 81.58 & 62.88 & 86.60 & 76.91 & 3.25 & 3.09 \\
\(\tau=10,\mathbf R=0\) & 60.83 & 77.12 & 82.53 & 79.31 & 58.34 & 83.19 & 73.02 & 3.02 & 2.89 \\
\(\tau=100,\mathbf R=0\) & 60.18 & 76.82 & 81.97 & 78.72 & 57.98 & 82.63 & 71.82 & 3.01 & 2.86 \\
\(\tau=500,\mathbf R=0\) & 58.92 & 75.88 & 80.62 & 77.43 & 55.87 & 80.58 & 69.73 & 2.93 & 2.78 \\
\(\tau=999,\mathbf R=0\) & 56.88 & 74.52 & 78.59 & 75.83 & 53.27 & 78.13 & 67.58 & 2.79 & 2.68 \\
\(\tau=999,\mathbf R=\boldsymbol{\epsilon}\) & 57.81 & 75.12 & 79.52 & 76.57 & 54.53 & 79.02 & 68.48 & 2.87 & 2.73 \\
\bottomrule
\end{tabular*}
\end{table}

\FloatBarrier

\subsection{Scope and Limitations}
\label{app:limitations}

\rev{The transition-state references in this work are approximated by the
highest-energy internal frames along substrate--pocket cluster paths computed
with GFN2-xTB. Each record supplies one computed path, and geometric evaluation
therefore measures agreement with these computational path-derived references
rather than with experimentally characterized transition states.}

\rev{Our primary goal is to study whether transition-state and reaction-path
supervision can serve as useful process-level inductive bias for enzyme-conditioned
prediction. Accordingly, \method should not be interpreted as establishing
experimentally exact transition states or complete enzyme-catalyzed reaction
mechanisms. The path-derived transition-state estimate serves as an operational
intermediate representation through which process-aware supervision is transferred
to product generation and enzyme compatibility ranking. The downstream results
are intended to evaluate the predictive utility of this representation, while
the geometric analyses characterize its consistency with the computational
supervision used in this work.}

\rev{Widely used benchmarks provide computed TS structures or path configurations
for small gas-phase reactions \citep{grambow2020reactants,schreiner2022transition1x,choi2023tsprediction}.
Only 545 enzyme--reactant pairs (1.57\%) in our dataset have multiple recorded
products, indicating limited coverage of alternative products. Multiple frames
within a path provide return/advance supervision, but one reference path does
not resolve competing mechanisms. With sufficient enzyme-specific data, we will
extend supervision to paths generated from different pocket conformations and
substrate poses.}

\rev{The model requires enzyme residue features, within-system structures, and
site annotations, whose availability and quality affect its application. It does
not require a docked enzyme--reactant complex. Future work may evaluate higher-level
electronic-structure references, multiple competing reaction pathways, kinetic
and energetic quantities, and experimental validation to further assess the
physical fidelity of the generated transition-state estimates.}

Compatibility labels distinguish observed enzymes from unannotated alternatives
after known-positive exclusion and support candidate ranking.
\rev{As experimentally verified inactive enzyme--reactant pairs become available,
we will incorporate them into training and assess ranking under matched assay
conditions.} Product and
transition-state comparisons use the adaptations described in their evaluation sections.

\subsection{Reaction-to-Transition-State Trajectories}
\label{app:reaction-trajectories}

Figure~\ref{fig:reaction-trajectories-ten} extends Figure~\ref{fig:ts-trajectories}
to ten reaction schemes and two-distance projections. All displayed model
trajectories start from the same reactant geometry. Coral \method curves show
25 sampled input states from the zero-residual reactant anchor and the final
prediction. Dashed blue curves connect MolecularGSM frames to the
path-derived TS reference. Baseline endpoints use the reactant-only adaptations in
Appendix~\ref{app:ts-intrinsic-evaluation}, selecting one of four candidates by
Eq.~\eqref{eq:app-structural-score}. Marker definitions follow Figure~\ref{fig:ts-trajectories}.
Schemes omit water and protons and abbreviate cofactors.

\begin{figure}[!htbp]
    \centering
    \includegraphics[width=\linewidth]{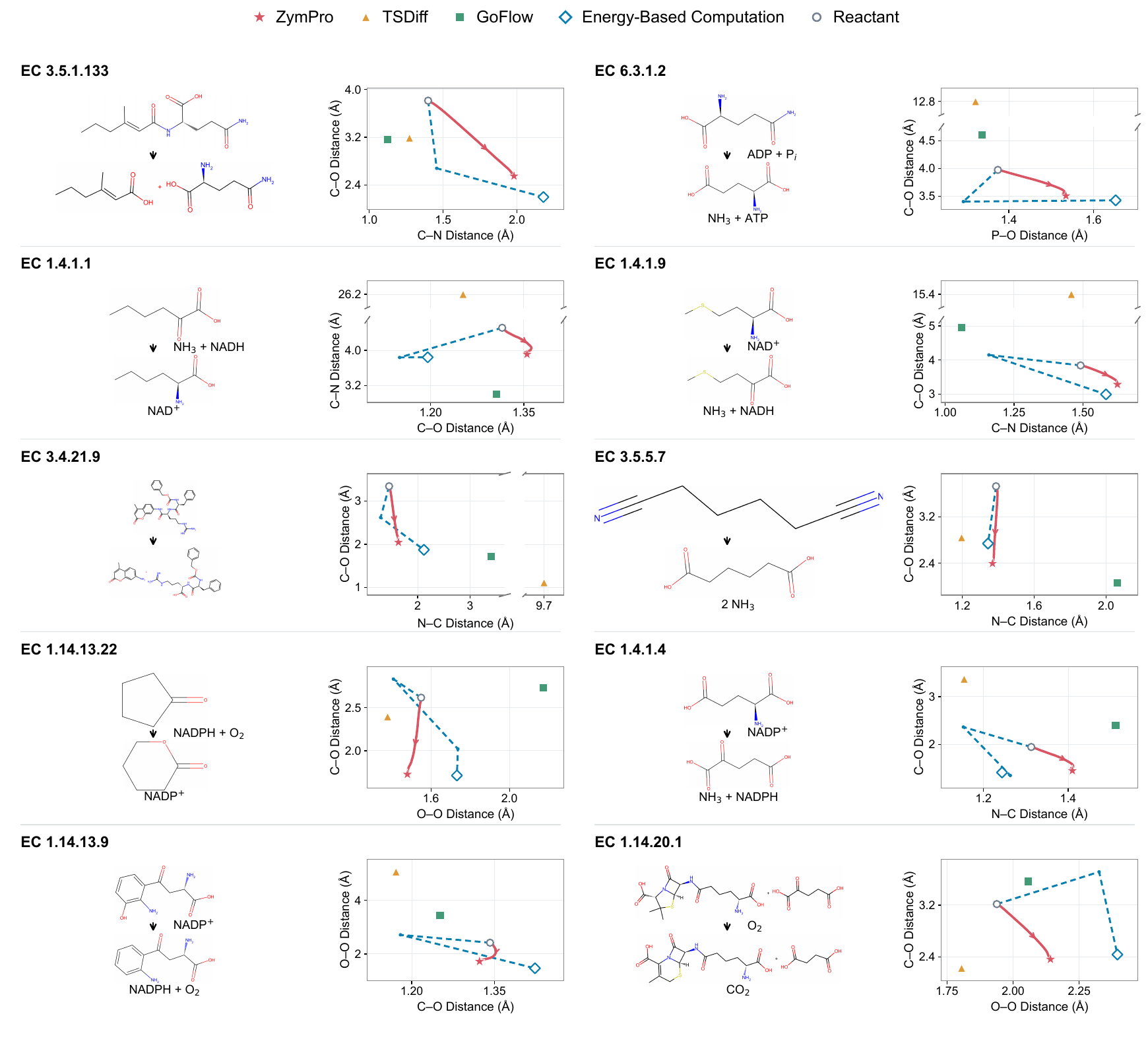}
    \caption{Reaction schemes, distance trajectories, and TS estimates from \method, TSDiff, and GoFlow for ten cases. EC labels
    identify enzyme classes; markers and colors match Figure~\ref{fig:ts-trajectories}.
    Axis breaks indicate omitted distance ranges.}
    \label{fig:reaction-trajectories-ten}
\end{figure}

\FloatBarrier
\endgroup

\begingroup
\color{rebuttalblue}
\captionsetup{labelfont={color=rebuttalblue},textfont={color=rebuttalblue}}

\subsection{Computational Costs}
\label{app:computational-cost}

\noindent\textbf{TS Data Preparation and Training.}
TS data preparation used two Intel Xeon Platinum 8336C processors with
64 physical cores and 128 logical CPUs. Each worker was allocated four
logical CPUs, with 24 workers running concurrently. The 99,278 computational
attempts, including failures, retries, and timeouts, consumed
71,122.52 logical CPU-hours. Model training used eight NVIDIA RTX A6000 GPUs;
Table~\ref{tab:rebuttal-training-cost} reports the training costs.

\begin{table}[!htbp]
\centering
\color{rebuttalblue}
\footnotesize
\caption{\rev{Computational costs of \method training.}}
\label{tab:rebuttal-training-cost}
\begin{tabular}{@{}lr@{}}
\toprule
Training stage & GPU-hours \\
\midrule
TS-generator training & 28.99 \\
Product-model pretraining & 25.78 \\
Product-model fine-tuning & 106.46 \\
Compatibility-ranker training & 17.58 \\
\textbf{Total} & \textbf{178.81} \\
\bottomrule
\end{tabular}
\end{table}

\noindent\textbf{Inference and Baseline Comparisons.}
Inference was benchmarked on a single NVIDIA RTX A6000. Product-generation
timings use 64 test inputs with batch size 8, beam size 5, and maximum
decoding length 224. Ranking timings use 128 test groups with batch size
16 groups and four candidate enzymes per group. Each timing evaluation
therefore contains eight inference batches. TS generation and selection take
0.546 s/input: each round generates four candidates using 25 DDIM steps per
candidate, followed by the fixed geometry-based selector. Product decoding
takes 0.406 s/input, yielding 0.952 s/input for the complete pipeline.
Tables~\ref{tab:rebuttal-product-cost} and~\ref{tab:rebuttal-ranking-cost}
compare downstream costs; both exclude the TS-generator component from
\method's training and inference costs.

\begin{table}[!htbp]
\centering
\color{rebuttalblue}
\footnotesize
\caption{\rev{Product-generation training and inference costs. \method entries
exclude TS-generator training and TS generation/selection.}}
\label{tab:rebuttal-product-cost}
\begin{tabular}{@{}lrr@{}}
\toprule
Model & Training (GPU-hours) & Inference (s/input) \\
\midrule
Graph2SMILES & 48.51 & 0.101 \\
Molecular Transformer & 9.74 & 0.071 \\
EC3-MT & 10.39 & 0.073 \\
ReactionT5 & 32.11 & 0.111 \\
Chemformer & 13.46 & 0.165 \\
\method & 132.23 & 0.406 \\
\bottomrule
\end{tabular}
\end{table}

\begin{table}[!htbp]
\centering
\color{rebuttalblue}
\footnotesize
\caption{\rev{Compatibility-ranking training and inference costs. \method
entries exclude TS-generator training and TS feature extraction.}}
\label{tab:rebuttal-ranking-cost}
\begin{tabular}{@{}lrr@{}}
\toprule
Model & Training (GPU-hours) & Inference (ms/group) \\
\midrule
ReactZyme & 12.09 & 0.602 \\
EnzRank & 14.31 & 0.931 \\
FusionESP & 11.12 & 0.594 \\
\method & 17.58 & 0.586 \\
\bottomrule
\end{tabular}
\end{table}

\noindent\textbf{Single-Step Features versus Full TS Generation.}
Ranking extracts process features through one denoising and correction step
at the zero-residual reactant anchor, rather than sampling a complete TS for
each candidate enzyme. On the same 128 four-enzyme groups, Table~\ref{tab:rebuttal-ts-cost}
compares feature extraction with full generation and selection of four TS
candidates per enzyme, each using 25 DDIM steps. Full TS generation increases per-group processing time by more than
$120\times$ (2,398.85 vs.\ 19.37 ms), supporting single-step extraction for
scalable training and virtual screening.
Table~\ref{tab:ts-probe-sweep} in Appendix~\ref{app:additional-ablations}
examines performance under alternative single-step probe settings.

\begin{table}[!htbp]
\centering
\color{rebuttalblue}
\footnotesize
\caption{\rev{TS-processing time per four-enzyme ranking group on one RTX A6000.}}
\label{tab:rebuttal-ts-cost}
\begin{tabular}{@{}lr@{}}
\toprule
TS-processing procedure & Time (ms/group) \\
\midrule
Single-step denoising and correction for feature extraction & 19.366 \\
Full TS generation and selection for all four enzymes & 2,398.845 \\
\bottomrule
\end{tabular}
\end{table}
\FloatBarrier

\subsection{Repeated Inference and Prediction Stability}
\label{app:prediction-stability}

With the model frozen, we repeated complete TS generation, selection, and
product decoding using different sampling seeds. We canonicalized the
candidate products, averaged their prediction scores across rounds, and
selected the product with the highest average score. Table~\ref{tab:rebuttal-repeat-inference}
reports product-disjoint test accuracy, its standard deviation, and inference
time including TS generation on one RTX A6000. Repeated inference improves
Top-1 accuracy and reduces its standard deviation at increased inference cost.

\begin{table}[!htbp]
\centering
\color{rebuttalblue}
\footnotesize
\caption{\rev{Product-generation accuracy and cost with repeated inference.
Each round generates four TS candidates. SD is in percentage points.}}
\label{tab:rebuttal-repeat-inference}
\begin{tabular}{@{}rrrrr@{}}
\toprule
Rounds & Total TS candidates & Time (s/input) & Top-1 (\%) & SD \\
\midrule
1 & 4 & 0.952 & 53.17 & 1.04 \\
2 & 8 & 1.831 & 54.10 & 0.90 \\
4 & 16 & 3.549 & 54.50 & 0.82 \\
8 & 32 & 6.970 & 54.55 & 0.82 \\
\bottomrule
\end{tabular}
\end{table}
\FloatBarrier

\subsection{Performance in Selected Enzyme Categories}
\label{app:category-performance}

Table~\ref{tab:rebuttal-category-performance} gives category-level
product-generation comparisons. \method achieves 83.81\% Top-1 accuracy for
phosphorus-group transferases, 80.66\% for carbon--sulfur bond-forming ligases,
and 92.00\% for oxidoreductases acting on NADH or NADPH. These results highlight \method's potential for prioritizing candidate
enzyme--substrate combinations in these synthetic categories. As larger datasets
of experimentally characterized enzyme-specific pathways become available,
we will further scale training and evaluate broader generalization.

\begin{table}[!htbp]
\centering
\color{rebuttalblue}
\footnotesize
\setlength{\tabcolsep}{2pt}
\caption{\rev{Product-generation Top-1 accuracy (\%) for selected enzyme
categories on the product-disjoint test set. MT denotes Molecular Transformer.}}
\label{tab:rebuttal-category-performance}
\begin{tabular*}{\columnwidth}{@{\extracolsep{\fill}}p{0.23\columnwidth}crrrrrr@{}}
\toprule
Enzyme category & EC & Graph2SMILES & MT & Chemformer & ReactionT5 & EC3-MT & \method \\
\midrule
Phosphorus-group transferases & 2.7 & 77.14 & 68.10 & 70.48 & 77.62 & 73.81 & \textbf{83.81} \\
Carbon--sulfur bond-forming ligases & 6.2 & 73.69 & 70.60 & 68.09 & 76.02 & 59.38 & \textbf{80.66} \\
Oxidoreductases acting on NADH or NADPH & 1.6 & 84.00 & 88.00 & 76.00 & 80.00 & 84.00 & \textbf{92.00} \\
\bottomrule
\end{tabular*}
\end{table}
\FloatBarrier

\subsection{Enzyme-Specific Changes in Predicted Geometry}
\label{app:enzyme-specific-geometry}

\noindent\textbf{Enzyme Substitution and Sampling Variability.}
We randomly selected two batches of 128 ranking test groups each. Each group
contains the observed enzyme and three EC-stratified alternatives. We fixed
reactant geometry and sampling seeds, substituted the enzyme input, and
measured the RMSE between predicted distance matrices over reaction-center
atom pairs. For comparison, we held the enzyme fixed and changed only the
sampling seed, using the same atom pairs. Table~\ref{tab:rebuttal-enzyme-swap}
shows that enzyme substitution produces changes 8.63 and 8.88 times as large
as the corresponding sampling variation in the two batches.

\begin{table}[!htbp]
\centering
\color{rebuttalblue}
\footnotesize
\caption{\rev{Mean reaction-center distance-matrix RMSE (\AA) between
predictions under enzyme substitution or sampling-seed changes.}}
\label{tab:rebuttal-enzyme-swap}
\begin{tabular}{@{}lrr@{}}
\toprule
Batch & Enzyme swap & Same enzyme, different seed \\
\midrule
First 128 groups & 0.05284 & 0.00612 \\
Second 128 groups & 0.05176 & 0.00583 \\
\bottomrule
\end{tabular}
\end{table}

\noindent\textbf{Consistency with Recorded Product Differences.}
We identified TS-test reaction pairs with identical reactant inputs but
different enzymes and recorded products, selecting one enzyme pair from each
eligible reactant group. This yielded 53 matched reaction pairs. With
reactant geometry and sampling seeds fixed, we checked whether enzyme-specific
bond formation corresponded to shorter predicted TS distances and
enzyme-specific cleavage to longer distances. For example, if a bond forms
in the product associated with enzyme A but not enzyme B, the corresponding
atoms should be closer in the TS predicted under enzyme A. We calculated
the fraction of directionally consistent atom pairs within each matched
reaction pair and then averaged across the 53 pairs.
Table~\ref{tab:rebuttal-matched-products} reports $82.37\pm0.77\%$ direction
accuracy for \method, outperforming \methodvariant{C} ($79.50\pm0.81\%$),
\methodvariant{T} ($76.24\pm0.56\%$), and the reactant-only baselines GoFlow~\citep{galustian2025goflow}
and TSDiff~\citep{kim2024tsdiff} (50.00\%; their predictions do not vary with the enzyme).
Together, these analyses show enzyme-dependent geometric
changes exceeding sampling variation and generally agreeing with recorded
enzyme-specific chemical transformations.

\begin{table}[!htbp]
\centering
\color{rebuttalblue}
\footnotesize
\caption{\rev{Consistency of enzyme-dependent TS distance changes with
recorded product bond changes across 53 matched reaction pairs.}}
\label{tab:rebuttal-matched-products}
\begin{tabular}{@{}lr@{}}
\toprule
Model & Mean direction accuracy (\%) \\
\midrule
Random Guess & 50.00 \\
GoFlow / TSDiff (reactant input only) & 50.00 \\
\methodvariant{T} & $76.24\pm0.56$ \\
\methodvariant{C} & $79.50\pm0.81$ \\
\method & $\mathbf{82.37}\pm0.77$ \\
\bottomrule
\end{tabular}
\end{table}
\FloatBarrier

\subsection{TS Geometry Quality and Downstream Performance}
\label{app:geometry-downstream-association}

We used 546 reactions shared by the TS test set and both downstream test
sets. We grouped them by reaction-center TS error relative to the computed
reference and evaluated Top-1 accuracy in both tasks
(Table~\ref{tab:rebuttal-geometry-downstream}). Product generation uses
generated geometry, whereas ranking uses single-step process features.
From the lowest- to highest-error group, product Top-1 decreases from
56.85\% to 46.47\%, and ranking Top-1 from 67.31\% to 59.10\%.
Thus, lower geometric prediction error is associated with higher downstream
accuracy.

\begin{table}[!htbp]
\centering
\color{rebuttalblue}
\footnotesize
\caption{\rev{Downstream Top-1 accuracy stratified by reaction-center TS
prediction error relative to the computational reference.}}
\label{tab:rebuttal-geometry-downstream}
\begin{tabular}{@{}lrr@{}}
\toprule
Reaction-center TS error (\AA) & Product Top-1 (\%) & Ranking Top-1 (\%) \\
\midrule
0.065--0.451 & \textbf{56.85} & \textbf{67.31} \\
0.455--2.187 & 54.62 & 64.95 \\
2.201--6.769 & 49.21 & 62.79 \\
6.785--28.633 & 46.47 & 59.10 \\
\bottomrule
\end{tabular}
\end{table}
\FloatBarrier
\endgroup

\end{document}